\documentclass[journal]{IEEEtran}
\usepackage[T1]{fontenc}
\usepackage{tgtermes}
\usepackage{amsmath,amssymb}
\usepackage{graphicx}
\usepackage{booktabs}
\usepackage{array}
\usepackage{xcolor}
\usepackage{tikz}
\usetikzlibrary{arrows.meta,calc,positioning}
\usepackage{microtype}
\usepackage{cite}
\usepackage{algorithm}
\usepackage{algpseudocode}
\usepackage[hidelinks]{hyperref}
\newcommand{\NClips}{1{,}980}
\newcommand{\NSubj}{55}
\newcommand{\NBeg}{31}
\newcommand{\NExp}{24}
\newcommand{\ClipsBeg}{1{,}116}
\newcommand{\ClipsExp}{864}
\newcommand{\ClipsPerSubj}{36}
\newcommand{\NRoom}{8}
\newcommand{\NHallExp}{16}
\newcommand{\NHallSubj}{47}
\newcommand{\NHallClips}{1{,}692}

\newcommand{\MajStroke}{25.0}
\newcommand{\AccFullStroke}{79.4}
\newcommand{\SdFullStroke}{6.4}
\newcommand{\SeedSdFullStroke}{1.2}

\newcommand{\AccAdaptiveStroke}{83.6}

\newcommand{\AccBoneStroke}{79.5}

\newcommand{\AccTwoStreamStroke}{82.4}

\newcommand{\AccTcnStroke}{85.9}

\newcommand{\AccLstmStroke}{83.2}

\newcommand{\AccTransformerStroke}{83.4}

\newcommand{\AccMlpStroke}{82.8}

\newcommand{\AccStaticStroke}{55.7}

\newcommand{\AccNullStroke}{16.1}

\newcommand{\AccBackgroundStroke}{19.8}

\newcommand{\DiffAdaptiveStroke}{+4.4}
\newcommand{\LoAdaptiveStroke}{+2.6}
\newcommand{\HiAdaptiveStroke}{+6.1}
\newcommand{\DiffNoGraphStroke}{$-$3.7}
\newcommand{\LoNoGraphStroke}{$-$5.4}
\newcommand{\HiNoGraphStroke}{$-$2.0}

\newcommand{\DiffTcnStroke}{+6.6}
\newcommand{\LoTcnStroke}{+4.6}
\newcommand{\HiTcnStroke}{+8.8}
\newcommand{\DiffLstmStroke}{+4.0}
\newcommand{\LoLstmStroke}{+2.0}
\newcommand{\HiLstmStroke}{+6.0}
\newcommand{\DiffTransformerStroke}{+4.2}
\newcommand{\LoTransformerStroke}{+2.1}
\newcommand{\HiTransformerStroke}{+6.3}
\newcommand{\DiffMlpStroke}{+3.5}
\newcommand{\LoMlpStroke}{+1.4}
\newcommand{\HiMlpStroke}{+5.7}

\newcommand{\DiffNoAugStroke}{$-$6.1}

\newcommand{\OrderDiffStroke}{$-$8.8}
\newcommand{\OrderLoStroke}{$-$11.5}
\newcommand{\OrderHiStroke}{$-$6.1}
\newcommand{\MajSkill}{56.4}
\newcommand{\AccFullSkill}{79.7}

\newcommand{\SeedSdFullSkill}{0.4}
\newcommand{\BalFullSkill}{79.2}

\newcommand{\AccTcnSkill}{83.7}

\newcommand{\AccLstmSkill}{84.4}

\newcommand{\AccTransformerSkill}{84.0}

\newcommand{\AccMlpSkill}{83.5}

\newcommand{\AccStaticSkill}{75.4}

\newcommand{\AccShuffleSkill}{75.6}

\newcommand{\AccHandSkill}{70.7}

\newcommand{\AccBodySkill}{63.0}

\newcommand{\AccLengthSkill}{65.6}

\newcommand{\AccBackgroundSkill}{89.9}
\newcommand{\SdBackgroundSkill}{8.7}
\newcommand{\BalBackgroundSkill}{89.7}

\newcommand{\DiffBackgroundSkill}{+10.1}
\newcommand{\LoBackgroundSkill}{+3.4}
\newcommand{\HiBackgroundSkill}{+16.7}

\newcommand{\MajHall}{66.6}

\newcommand{\BalFullHall}{78.5}

\newcommand{\AccTwoStreamHall}{83.3}

\newcommand{\AccBackgroundHall}{86.9}
\newcommand{\SdBackgroundHall}{11.8}

\newcommand{\GapStroke}{1.4}

\newcommand{\FoldMinStroke}{68.4}
\newcommand{\FoldMaxStroke}{83.8}

\newcommand{\GapSkill}{2.1}

\newcommand{\FoldMinSkill}{75.2}
\newcommand{\FoldMaxSkill}{89.3}

\newcommand{\GapHall}{3.0}

\newcommand{\OrigFinalStroke}{79.6}
\newcommand{\OrigBestStroke}{81.7}
\newcommand{\OrigFinalSkill}{80.5}
\newcommand{\OrigBestSkill}{82.4}

\newcommand{\RecallExpHallFull}{73.4}
\newcommand{\RecallExpRoomFull}{79.1}

\newcommand{\RecallExpHallStatic}{68.9}
\newcommand{\RecallExpRoomStatic}{83.8}

\newcommand{\RecallExpHallTcn}{76.4}
\newcommand{\RecallExpRoomTcn}{94.6}
\newcommand{\RecallBegBackground}{90.1}
\newcommand{\RecallExpHallBackground}{84.2}
\newcommand{\RecallExpRoomBackground}{99.7}
\newcommand{\AllModelOnHall}{79.8}
\newcommand{\HallModelOnHall}{79.8}
\newcommand{\FhVolleyToFh}{26.5}
\newcommand{\BhVolleyToBh}{27.9}
\newcommand{\SmashToServe}{21.2}
\newcommand{\ServeToSmash}{10.5}
\newcommand{\BgLoSkill}{88.3}
\newcommand{\BgHiSkill}{91.8}

\newcommand{\BgSettings}{12}
\newcommand{\InBorderNarrow}{679}
\newcommand{\NClearNarrowSkill}{1{,}301}
\newcommand{\AccClearNarrowSkill}{93.1}

\newcommand{\InBorderWide}{1{,}001}
\newcommand{\NClearWideSkill}{979}
\newcommand{\AccClearWideSkill}{92.8}

\newcommand{\NFrames}{145{,}733}
\newcommand{\DupPairs}{12}

\newcommand{\DupSame}{11}
\newcommand{\FramesBeg}{77}
\newcommand{\FramesExp}{66}
\newcommand{\NRuns}{585}

\newcommand{\CiLoBackgroundSkill}{83.0}
\newcommand{\CiHiBackgroundSkill}{95.4}
\newcommand{\RightBackgroundSkill}{50}

\newcommand{\Permutations}{200}
\newcommand{\PermMeanSkill}{49.0}
\newcommand{\PermMaxSkill}{68.1}

\newcommand{\PermMaxHall}{74.4}

\newcommand{\SubjAucFull}{96.2}

\newcommand{\PlayersBone}{47}

\newcommand{\AucLstm}{90.6}

\newcommand{\PlayersMlp}{52}

\newcommand{\AucBackground}{96.6}
\newcommand{\SubjAucBackground}{97.0}

\newcommand{\DiffBgVsLstm}{+5.3}
\newcommand{\LoBgVsLstm}{$-$2.4}
\newcommand{\HiBgVsLstm}{+12.9}
\newcommand{\DiffBgVsTwoHall}{+3.6}
\newcommand{\LoBgVsTwoHall}{$-$5.0}
\newcommand{\HiBgVsTwoHall}{+12.5}
\newcommand{\DiffTcnVsAdaptive}{+2.3}
\newcommand{\LoTcnVsAdaptive}{+0.6}
\newcommand{\HiTcnVsAdaptive}{+3.9}
\newcommand{\DiffTcnVsLstm}{+2.7}
\newcommand{\LoTcnVsLstm}{+1.5}
\newcommand{\HiTcnVsLstm}{+4.0}
\newcommand{\DiffTcnVsTransformer}{+2.5}
\newcommand{\LoTcnVsTransformer}{+1.1}
\newcommand{\HiTcnVsTransformer}{+3.9}
\newcommand{\DiffTcnVsMlp}{+3.1}
\newcommand{\LoTcnVsMlp}{+1.4}
\newcommand{\HiTcnVsMlp}{+4.8}
\newcommand{\PlayersAllWrong}{3}
\newcommand{\PlayersAllRight}{47}
\newcommand{\PlayersNetWrongProbeRight}{2}

\newcommand{\ProbeLeft}{91.1}

\newcommand{\ProbeRight}{90.9}

\newcommand{\ProbeTop}{92.0}

\newcommand{\ProbeGrey}{90.8}

\newcommand{\ProbeMeanColour}{51.9}

\newcommand{\PoseScoreBeg}{0.815}
\newcommand{\PoseScoreExpHall}{0.801}
\newcommand{\PoseScoreExpRoom}{0.865}
\newcommand{\OccTopFullStroke}{left wrist}
\newcommand{\OccTopDropFullStroke}{17.7}
\newcommand{\OccTopTcnStroke}{left wrist}

\newcommand{\OccPeakWindowStroke}{4}

\newcommand{\CkptAccStroke}{80.6}

\newcommand{\CkptAccSkill}{78.7}

\newcommand{\PoseMs}{0.5}

\def\DemoStroke{0.027,0.955,0.000,0.017,0.000,0.000}
\def\DemoGroup{0.970,0.030}
\def\DemoProbe{0.770,0.230}

\hypersetup{pdftitle={Predicting a Tennis Player's Skill Level Without Seeing the Player},
  pdfauthor={Mochamad Rizal Fauzan, Purit Hongjirakul, Doan Pham Thao Nhu, Yu-Ching Kuo, Jeslin Konthoujam}, pdfkeywords={dataset bias, shortcut learning, skill assessment, skeleton-based action recognition, tennis}}

\begin{document}

\title{Predicting a Tennis Player's Skill Level\\
Without Seeing the Player}

\newcommand{\authorcell}[2]{\begin{tabular}[t]{@{}c@{}}#1\\[2pt]
{\footnotesize National Taipei University of Technology}\\
{\footnotesize Taipei, Taiwan}\\
{\footnotesize #2}\end{tabular}}
\author{%
\authorcell{Mochamad Rizal Fauzan}{t114998415@ntut.edu.tw}\hspace{0.8cm}%
\authorcell{Purit Hongjirakul}{t114998411@ntut.edu.tw}\hspace{0.8cm}%
\authorcell{Doan Pham Thao Nhu}{t114998401@ntut.edu.tw}\\[8pt]
\authorcell{Yu-Ching Kuo}{tracy881209@gmail.com}\hspace{0.8cm}%
\authorcell{Jeslin Konthoujam}{t114998405@ntut.edu.tw}}

\markboth{Fauzan \MakeLowercase{\textit{et al.}}: Predicting a Tennis Player's Skill Level Without Seeing the Player}{Fauzan \MakeLowercase{\textit{et al.}}: Predicting a Tennis Player's Skill Level Without Seeing the Player}

\maketitle

\begin{abstract}
THETIS is a public tennis dataset with \NBeg\ amateurs and \NExp\ experienced players, and its two groups invite experiments on recognising skill from video.
We audit this use with five-fold cross-validation on unseen players.
A logistic regression that sees only two narrow strips at the left and right edges of one frame, downscaled to 64 by 48 pixels, predicts the group with \AccBackgroundSkill\% accuracy (majority class \MajSkill\%) and gets \RightBackgroundSkill\ of the \NSubj\ players right.
A graph convolutional network on the player's skeleton reaches \AccFullSkill\%, and the best of nine skeleton models \AccLstmSkill\%.
The strips still give \AccClearWideSkill\% when fitted and tested on the clips in which no detected person reaches them, and \AccBackgroundHall\% within the main recording hall.
They give \AccBackgroundStroke\% on six stroke classes, below the majority level of \MajStroke\%.
The group label is therefore entangled with the recording conditions, and accuracy on it does not show that a model judges skill.
On stroke recognition the graph network reaches \AccFullStroke\% and falls to \AccStaticStroke\% on a single frame, while a graph-free temporal network of similar size reaches \AccTcnStroke\%.
Occlusion shows that the arms in the middle of the swing carry the decision.
Finally, we report \DupPairs\ pairs of video files with duplicated frames, one of them filed under both an amateur and an experienced player.
The study covers one dataset and, of its modalities, only the RGB videos.
\end{abstract}


\section{Introduction}
\label{sec:intro}
\IEEEPARstart{C}{omputer} vision is increasingly used to measure sport from video, for broadcast analysis, tactics and coaching~\cite{thomas,naik,host}.
In tennis, how a stroke is produced matters for both performance and injury~\cite{elliott}, so a camera that could name a stroke and judge how well it was played would be useful to players who have no coach at hand.
The first of these abilities is action recognition.
The second is skill assessment, and it is considerably harder to supervise, because someone has to say how good each performance was.

A tempting way around that cost is to use a dataset that already contains two kinds of players.
THETIS, a public tennis dataset recorded with a Kinect, holds 12 kinds of shots performed by \NBeg\ amateurs and \NExp\ experienced players~\cite{thetis}.
Its authors suggest that a system could evaluate the expertise of the players as well as recognise the shot~\cite{thetis}, and later work has classified the two groups~\cite{tsatiris}.
A model is trained to separate the groups, tested on players it has not seen, and its accuracy is read as the accuracy of skill recognition.

The difficulty is that a group label describes a person, not a performance.
Everything that differs between the two groups can stand in for it: how people hold their body, how long they take, which clothes they wear, and where and when they were recorded.
Trained models are known to exploit such regularities when they are easier to learn than the intended concept~\cite{geirhos}, among them the background of an image~\cite{noisesignal,terra} and the scene in which an action takes place~\cite{dancemall,withouthuman}.
Splitting by subject, the usual safeguard against leakage~\cite{saeb,kapoor}, does not help here: a property shared by all experienced players is as present in the held-out ones as in those used for training.

\begin{figure*}[!t]
\centering
\includegraphics[width=\textwidth]{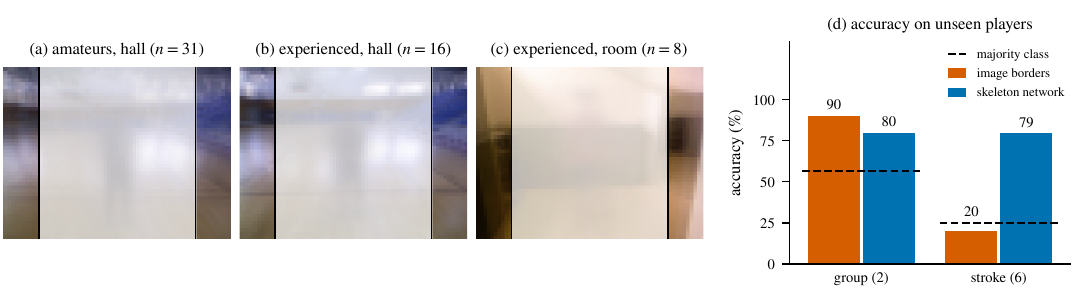}
\caption{The group label can be read from the edges of the picture. (a)--(c) First video frame, averaged over clips and then over subjects, for the three combinations of group and recording place. The classifier sees only the pixels left and right of the black lines; the paler centre is withheld from it. (d) Five-fold accuracy on unseen players of a logistic regression on those edge pixels, of the skeleton network, and of always predicting the majority class.}
\label{fig:background}
\end{figure*}

We began with a skeleton-based pipeline that classified the THETIS group of unseen players with about 80\% accuracy.
Before reading that number as skill, we asked what a model could achieve from the edges of the picture, away from the player.
The answer is \AccBackgroundSkill\% (Fig.~\ref{fig:background}).

\subsection{Research Questions}
This observation turns a modelling exercise into an audit of what THETIS can support.
We study its RGB videos and ask four questions.
\begin{itemize}
\item \textbf{Q1:} Can the group of an unseen player be predicted from information that has nothing to do with how that player moves, and if so, from what?
\item \textbf{Q2:} How accurately do skeleton models of different families recognise the stroke and the group of unseen players?
\item \textbf{Q3:} What do these models use: motion, the order of frames, the skeleton graph, particular joints and particular moments?
\item \textbf{Q4:} How much do the figures depend on the read-out rule, on which players are held out, and on the integrity of the files?
\end{itemize}

\subsection{Contributions}
The novelty of the study lies in the controls it applies and in what they show about a public dataset, not in a new network.
Its contributions are:
\begin{itemize}
\item A \emph{player-free control} for a person-level label: a logistic regression on two narrow border strips of one frame matches or exceeds, in predicting the THETIS group, every network we trained on the player's skeleton. We check this against players and bystanders in the strips, against the recording place, against chance and against the settings of the control, and we locate the image regions it reads.
\item A \emph{comparison of skeleton models} of graph, convolutional, recurrent, attention and fully connected type on identical subject-disjoint folds, inputs and training settings, over \NRuns\ training runs, with intervals that resample subjects.
\item An \emph{analysis of what the models use}, through single-frame, shuffled-order, no-velocity, permuted-label and graph controls, occlusion of joints and time windows, and examples of correct and failed predictions.
\item A \emph{record of pitfalls in the data and the protocol}: \DupPairs\ pairs of video files with duplicated frames, one of them filed under both groups, and the gain obtained by selecting the best epoch on the test fold.
\end{itemize}

The claim is about what the group label supports, not about the intentions of the dataset, which was released primarily for action recognition.
It also does not say that skill cannot be measured from video, only that accuracy on this label is not evidence of doing so.

\subsection{Organisation}
Section~\ref{sec:related} reviews the literature and states the gap this study addresses.
Section~\ref{sec:data} describes the data and formulates the problem, Section~\ref{sec:method} presents the system and its controls, and Section~\ref{sec:setup} the experimental setup.
Section~\ref{sec:results} reports quantitative and qualitative results, Section~\ref{sec:discussion} discusses them with their limitations, and Section~\ref{sec:conclusion} concludes.

\section{Literature Review}
\label{sec:related}
Six lines of work bear on this study: vision and sensing in racket sports, the studies that use THETIS, pose and skeleton-based recognition, skill assessment, dataset bias and evaluation practice.
The section ends with the gap between them.

\subsection{Vision and Sensing in Racket Sports}
Surveys cover computer vision in sport~\cite{thomas,naik} and human action recognition in sport in particular~\cite{host}.
In racket sports, much of the vision work follows the small, fast object: the ball in tennis and similar games~\cite{tracknet}, table-tennis events and ball position~\cite{ttnet}, and the three-dimensional flight of a badminton shuttle from one camera~\cite{monotrack}.
The stroke itself has been studied with body-worn inertial sensors, which give clean motion signals at the price of instrumenting the player.
Strokes have been detected and classified with several sensors~\cite{connaghan} or with a small wearable unit~\cite{kos}, skill level has been discriminated with a deep network on sensor data~\cite{aydin}, and the field use of such sensors has been reviewed~\cite{camomilla}.
Laboratory motion analysis with several cameras has related the movement of the upper limb in volleys to skill~\cite{katsumi}.
Video is cheaper than either, and it is the setting of this paper.

\subsection{Studies on THETIS}
THETIS was introduced with RGB, silhouette, depth and 2D and 3D skeleton data of 12 tennis actions by 31 amateurs and 24 experienced players~\cite{thetis}.
Its authors reported baselines under leave-one-person-out evaluation with space-time interest points, 60.23\% on depth and 54.40\% on 3D skeletons~\cite{thetis}.
Varia \emph{et al.} refined the noisy 3D skeletons and reported 93.65\% with activity feature vectors under the same protocol~\cite{varia}.
On the RGB videos, Mora and Knottenbelt classified the actions with image features and a three-layer recurrent network~\cite{mora}, Cai \emph{et al.} proposed a deep historical long short-term memory and report five-fold results~\cite{cai}, Hovad \emph{et al.} used SlowFast networks~\cite{hovad}, and Gao and Ju merged the actions into six stroke classes and compared recurrent models with attention on pretrained image features~\cite{gao}.
Skeleton graph networks have been applied to four stroke classes of the dataset with player-independent splits~\cite{powroznik}.
Features from such pipelines have also been turned into language feedback for players~\cite{talking}.

The group of the player has received less attention.
Tsatiris \emph{et al.} predicted the level of experience with variance-based shape descriptors of the Kinect data and an action-specific nearest-neighbour classifier~\cite{tsatiris}.
The level is described in a later paper on the same data as self-declared: experienced players had practised regularly or attended courses, and amateurs had seldom or never played~\cite{varia}.

Table~\ref{tab:thetiswork} summarises what we could establish.
The figures are not comparable with one another, because the input, the set of classes and the split all differ, and several reports do not state whether test players were also in the training set.
Where the split is random over videos, the other repetitions of a test clip can be in the training set.

\begin{table*}[!t]
\centering
\caption{Studies that report accuracy on THETIS, as far as their text or abstract could be read. ``Unseen'' says whether the report states that test players are absent from training. The figures use different inputs, classes and splits and must not be ranked against each other.}
\label{tab:thetiswork}
\footnotesize
\setlength{\tabcolsep}{4pt}
\begin{tabular}{@{}llllcl@{}}
\toprule
Study & Input & Task & Evaluation & Unseen & Reported accuracy \\
\midrule
Gourgari \emph{et al.}, 2013~\cite{thetis} & depth; 3D skeleton & 12 actions & leave one person out & yes & 60.23\% depth; 54.40\% skeleton \\
Tsatiris \emph{et al.}, 2017~\cite{tsatiris} & Kinect shape descriptors & expertise & action-specific $k$-NN & -- & not in abstract \\
Mora and Knottenbelt, 2017~\cite{mora} & RGB features + LSTM & 12 actions & leave one out, per~\cite{cai} & -- & 47\%, as cited by~\cite{cai} \\
Varia \emph{et al.}, 2018~\cite{varia} & refined 3D skeleton & 12 actions & leave one person out & yes & 93.65\% \\
Cai \emph{et al.}, 2018~\cite{cai} & RGB & 12 actions & five-fold & -- & 74\% (best) \\
Hovad \emph{et al.}, 2024~\cite{hovad} & RGB, SlowFast & 12 actions & 70/20/10 split & -- & 73.96\% \\
Gao and Ju, 2024~\cite{gao} & RGB features + GRU & 6 strokes & 1584/204/192 videos & -- & 82\% (best model) \\
Powro\'znik \emph{et al.}, 2025~\cite{powroznik} & skeleton, graph network & 4 strokes & player-independent splits & yes & above 90\% \\
\midrule
This study & RGB $\rightarrow$ 2D skeleton & 6 strokes & five-fold by subject & yes & \AccTcnStroke\% (temporal CNN) \\
This study & image borders only & group & five-fold by subject & yes & \AccBackgroundSkill\% \\
\bottomrule
\multicolumn{6}{@{}l}{--\,: not stated in what we could read.}
\end{tabular}
\end{table*}

\subsection{Pose and Skeleton-Based Recognition}
Two-dimensional pose can be assembled bottom-up from part detections~\cite{openpose}, or estimated top-down for each detected person with a convolutional or transformer backbone~\cite{simplebase,hrnet,vitpose}.
Lightweight designs target real-time and on-device use~\cite{blazepose,rtmpose}, and RTMPose treats localisation as classification over coordinate bins~\cite{simcc}.
These estimators are commonly trained on still images such as COCO~\cite{coco}.
Following a person through a video needs an association step, for which simple and effective trackers exist~\cite{sort,bytetrack}.

A skeleton sequence discards appearance, which makes it attractive when the scene should not matter.
Recognition from joint coordinates has used recurrent units such as the long short-term memory~\cite{lstm} and convolutions over joint co-occurrence~\cite{hcn}.
ST-GCN introduced graph convolutions~\cite{gcn} over the skeleton combined with temporal convolutions~\cite{stgcn}.
Its successors learn or refine the topology~\cite{agcn,ctrgcn}, use directed graphs over joints and bones~\cite{dgnn}, mix several scales~\cite{msg3d} or add an information-bottleneck objective~\cite{infogcn}, and two-stream variants combine joint positions with bone vectors~\cite{agcn}.
Other routes apply three-dimensional convolutions to pose heatmaps~\cite{posec3d}, learn motion representations in advance~\cite{motionbert} or use self-attention~\cite{transformer}.
These methods are usually compared on large benchmarks with tens of thousands of clips or more~\cite{ntu,ntu120,kinetics}.
Which family is preferable on a few thousand clips from 55 people is a separate, practical question.
Graph networks have also been used on three-dimensional tennis shots recorded by others with optical motion capture~\cite{skublewska}.

\subsection{Action Quality and Skill Assessment}
Action quality assessment predicts how well an action was performed, from early work on pose and frequency features~\cite{pirsiavash} to deep regression of judges' scores for Olympic and diving events~\cite{scoreoly,mtlaqa,usdl,core} and models of relations between joints~\cite{pan}.
Skill has also been ranked between pairs of videos of the same task~\cite{whosbetter,proscons}, and fine-grained datasets annotate the phases of each action so that quality can be tied to them~\cite{finegym,finediving}.
All of these rest on a score or a ranking of \emph{performances}.
A group label assigned once to each person is weaker: it cannot say that one swing was better than another, and it is perfectly tied to identity.

\subsection{Dataset Bias and Shortcut Learning}
Datasets carry signatures that a classifier can learn in place of the task~\cite{torralba}, and deep networks readily adopt such shortcuts~\cite{geirhos}.
Object recognition can succeed to a surprising degree from backgrounds alone~\cite{noisesignal}, and recognition degrades in new places when place and class were linked in training~\cite{terra}.
In video, scene context predicts actions~\cite{resound,dancemall}, sequences with the human removed remain partly classifiable~\cite{withouthuman}, and actions performed out of their usual context expose models that relied on it~\cite{mimetics}.
Resampling has been proposed to remove such representation bias~\cite{repair}.
In medical imaging, models have relied on how a dataset was assembled instead of on the pathology~\cite{covidshortcut}.
Documentation of how data were collected, as datasheets prescribe, helps a user foresee these problems~\cite{datasheets}.

\subsection{Evaluation Practice}
Clips of one person are not independent samples~\cite{hurlbert}, and splitting them by record instead of by subject overestimates accuracy~\cite{saeb}.
Cross-validation on small samples has a large variance that is hard to estimate~\cite{bengio,varoquaux}, several sources of variation matter when methods are compared~\cite{bouthillier}, and choosing settings on the data used for reporting biases results upwards~\cite{cawley,varmasimon}.
Leakage is a frequent cause of irreproducible findings~\cite{kapoor}, and careful re-evaluation has changed the picture on established benchmarks~\cite{recht,musgrave}.

\subsection{Research Gap and Novelty}
\label{sec:gap}
Three gaps follow from this review.
First, work on THETIS has concentrated on recognising the action.
Where the group of the player is predicted, the question is how well a given descriptor does it; in what we could read of the studies in Table~\ref{tab:thetiswork}, we found no test of what the label can be predicted from when the player is removed.
Second, the bias literature examines mostly labels of objects and actions; a label of \emph{persons} recorded in groups has the additional property that subject-disjoint splitting cannot protect against it.
Third, reports on THETIS differ in classes and splits and often do not state whether test players were seen in training, which leaves open how skeleton model families compare on unseen players.
Table~\ref{tab:gap} relates each gap to what this paper does.

\begin{table*}[!t]
\centering
\caption{Gaps identified in the literature and how this study addresses them.}
\label{tab:gap}
\footnotesize
\renewcommand{\arraystretch}{1.2}
\begin{tabular}{@{}p{0.27\textwidth}p{0.49\textwidth}p{0.18\textwidth}@{}}
\toprule
Gap & What this study does & Where \\
\midrule
No control for a group label that belongs to persons & Predicts the group from image borders that exclude the player; checks bystanders, place, chance, settings and image regions & Secs.~\ref{sec:controls}, \ref{sec:q1} \\
Unclear which skeleton model family suits this data size & Compares graph, convolutional, recurrent, attention and fully connected models on the same subject-disjoint folds, three seeds each & Secs.~\ref{sec:models}, \ref{sec:q2} \\
Unclear what skeleton models rely on & Removes motion, order, graph edges, labels, joints and time windows one at a time; shows successes and failures & Secs.~\ref{sec:q3}, \ref{sec:qual} \\
Read-out rule, fold choice and file integrity rarely reported & Reads the same histories four ways, reports every fold and seed, hashes every decoded frame & Secs.~\ref{sec:q4}, \ref{sec:dup} \\
\bottomrule
\end{tabular}
\end{table*}

\section{Data and Problem Formulation}
\label{sec:data}

\subsection{THETIS as Recorded}
The dataset paper describes 12 tennis actions performed by 31 amateurs and 24 experienced players and recorded with a static Kinect placed in front of the player~\cite{thetis}.
The recordings were made in two indoor places, amateurs saw each action demonstrated by an instructor before performing it, and the background varies, with other people moving behind the player~\cite{thetis}.
The paper offers the data freely for research; the repository carries no separate licence file.
Subjects p1--p31 are the amateurs and p32--p55 the experienced players.

\begin{figure*}[!t]
\centering
\includegraphics[width=\textwidth]{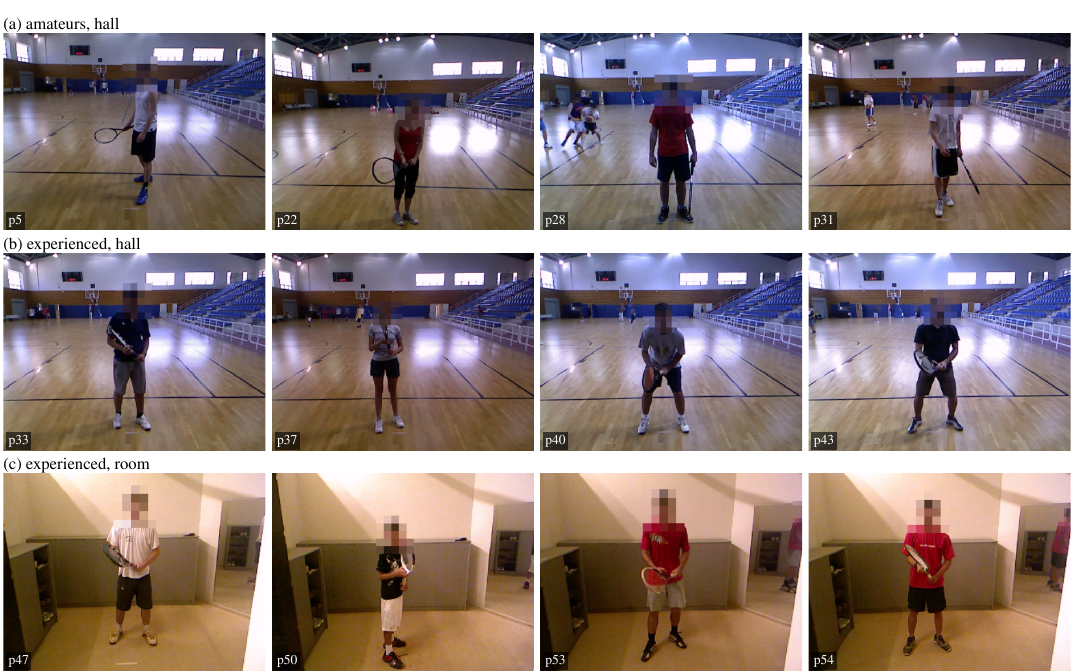}
\caption{First frames of flat-forehand clips of four randomly drawn subjects for each combination of group and recording place. No amateur was recorded in the room. Heads are pixelated by us.}
\label{fig:dataset}
\end{figure*}

The paper does not state which subjects were recorded where.
From the images, all amateurs and \NHallExp\ experienced players were recorded in a sports hall, and the \NRoom\ experienced players p47--p54 in a small room (Fig.~\ref{fig:dataset}).
A two-cluster $k$-means of the border pixels of all clips recovers this list and disagrees on one clip only, which turns out to be a duplicate (Section~\ref{sec:dup}).
In the collected data, recording place and group are therefore linked, whether or not the players differ.

We use the RGB videos, three clips per subject and action: \NClips\ clips, \ClipsPerSubj\ per subject, \ClipsBeg\ from amateurs and \ClipsExp\ from experienced players, with \NFrames\ frames in total.
The median clip has \FramesBeg\ frames for amateurs and \FramesExp\ for experienced players.

\subsection{Notation}
Table~\ref{tab:notation} collects the symbols.
Clip $i$ is performed by subject $s(i)$, has stroke class $y_i\in\{1,\dots,6\}$ and inherits the group $g_i=g(s(i))\in\{0,1\}$ of its subject, with 1 for experienced.
The group is thus a function of the subject alone: it takes one value for all \ClipsPerSubj\ clips of a person.

\begin{table}[!t]
\centering
\caption{Notation.}
\label{tab:notation}
\footnotesize
\begin{tabular}{@{}ll@{}}
\toprule
Symbol & Meaning \\
\midrule
$\mathbf{V}_i$, $T_i$ & RGB video of clip $i$ and its number of frames \\
$s(i)$ & subject who performs clip $i$ \\
$y_i$, $g_i$ & stroke class and player group of clip $i$ \\
$\mathbf{K}_t$, $\mathbf{c}_t$ & 17 keypoints of frame $t$ and their confidences \\
$\mathbf{p}_{t,j}$, $\mathbf{p}'_{t,j}$ & raw and normalised position of joint $j$ \\
$\mathbf{h}_t$, $\mathbf{s}_t$ & hip and shoulder midpoints \\
$\mathbf{X}_i$ & network input, $4{\times}64{\times}17$ \\
$\mathbf{b}_i$ & border pixels of the first frame, 2880 values \\
$\mathbf{A}$, $\hat{\mathbf{A}}$ & skeleton adjacency and its normalised form \\
$f_\theta$ & classifier with parameters $\theta$ \\
$\mathcal{S}_k$ & held-out subjects of fold $k=1,\dots,5$ \\
$a_k(e)$ & accuracy on fold $k$ after epoch $e$ \\
\bottomrule
\end{tabular}
\end{table}

\subsection{Tasks}
The \emph{stroke} task predicts $y_i$ in six classes, formed from the 12 THETIS actions as in Table~\ref{tab:classes}.
The \emph{group} task predicts $g_i$.
A third setting, \emph{hall only}, repeats the group task after removing the \NRoom\ subjects recorded in the room from training and test data, which leaves \NHallSubj\ subjects and \NHallClips\ clips.
It removes the difference of place, but not differences of day, camera position or bystanders inside the hall.

\begin{table}[!t]
\centering
\caption{The six stroke classes and the THETIS actions they contain.}
\label{tab:classes}
\footnotesize
\begin{tabular}{@{}llc@{}}
\toprule
Class & THETIS actions & Clips \\
\midrule
Backhand & one-handed, two-handed, slice & 495 \\
Forehand & flat, open stance, slice & 495 \\
Serve & flat, kick, slice & 495 \\
Backhand volley & backhand volley & 165 \\
Forehand volley & forehand volley & 165 \\
Smash & smash & 165 \\
\bottomrule
\end{tabular}
\end{table}

\subsection{Subject-Disjoint Folds}
The subjects are divided once into five sets $\mathcal{S}_1,\dots,\mathcal{S}_5$ of 10 to 12 people, stratified by group (Table~\ref{tab:subjects}).
Fold $k$ trains on $\{i: s(i)\notin\mathcal{S}_k\}$ and tests on $\{i: s(i)\in\mathcal{S}_k\}$, so no person appears on both sides.
All tasks, models and controls use these same sets.

\section{Method}
\label{sec:method}

\subsection{Overview}
\begin{figure*}[!t]
\centering
\input{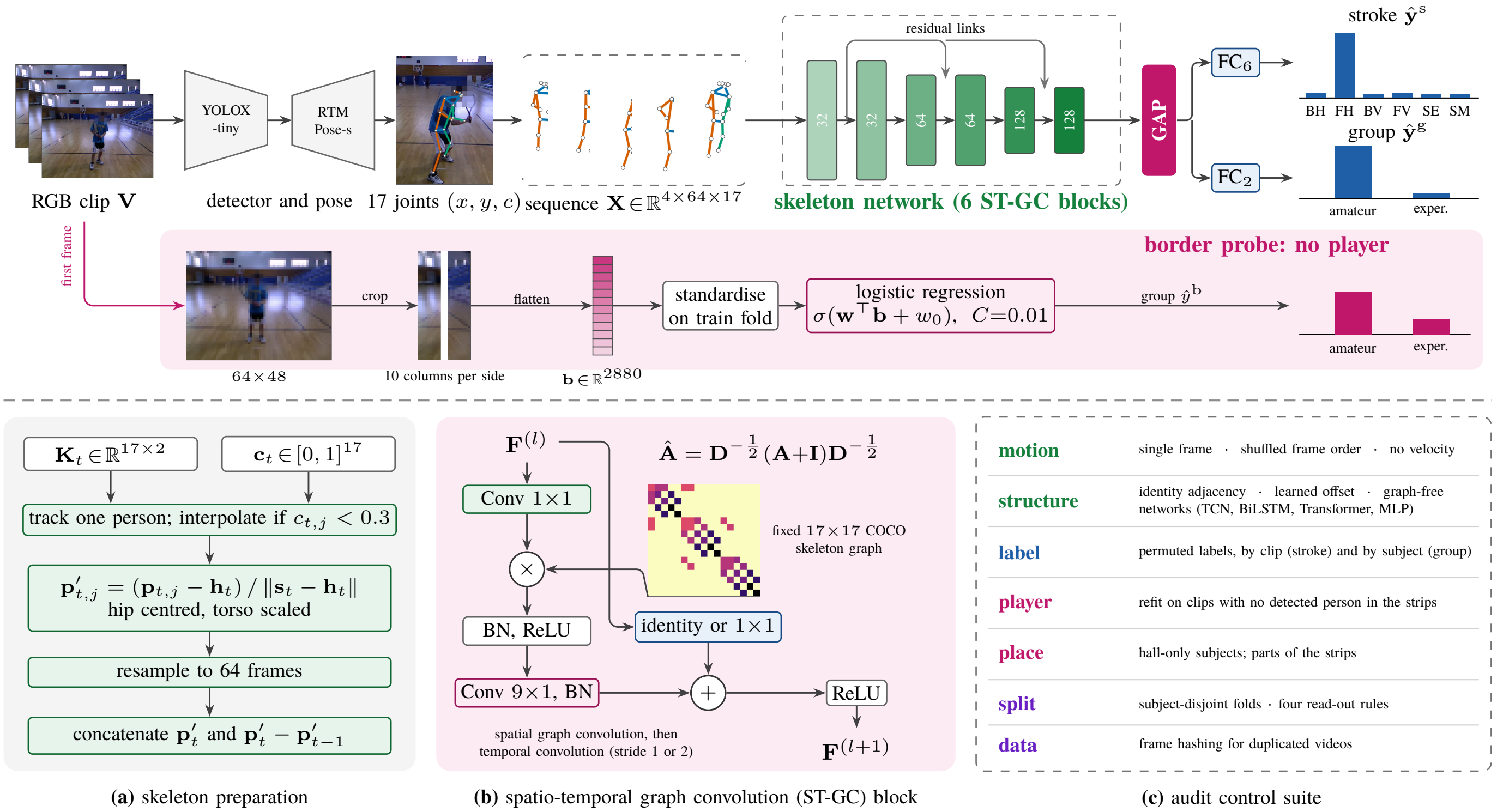}
\caption{System architecture. \emph{Top:} the skeleton path, from RGB clip to stroke and group probabilities. \emph{Middle:} the border probe, which receives only ten pixel columns at each side of one downscaled frame. Images and bar heights belong to one slice forehand of a held-out amateur; the head is pixelated for display only. \emph{Bottom:} (a) preparation of the skeleton sequence, (b) one spatio-temporal graph convolution block, with the fixed normalised adjacency drawn as a matrix, and (c) the controls of the audit, grouped by the property each one removes or tests.}
\label{fig:arch}
\end{figure*}

The system has two paths that receive the same clip (Fig.~\ref{fig:arch}).
The \emph{skeleton path} detects the player, estimates the pose in every frame, normalises the joint sequence and classifies it.
The \emph{border path} keeps only the two edges of the first frame and classifies them with a linear model.
The first path is what one would build to recognise strokes and skill.
The second is a control that cannot see the player: whatever it achieves is owed to something else.

\subsection{From Video to Skeleton Sequence}
People are detected with YOLOX-tiny~\cite{yolox} and their 17 keypoints in the COCO layout~\cite{coco} estimated with the small model of RTMPose~\cite{rtmpose}.
One person is followed through the clip, starting from the largest box and continuing with the nearest hip midpoint.
Joints with confidence $c_{t,j}<0.3$ are interpolated in time.
Each frame is then centred on the hips and scaled by the torso,
\begin{equation}
\mathbf{p}'_{t,j}=\frac{\mathbf{p}_{t,j}-\mathbf{h}_t}{\lVert \mathbf{s}_t-\mathbf{h}_t\rVert_2},
\label{eq:norm}
\end{equation}
where $\mathbf{h}_t$ and $\mathbf{s}_t$ are the hip and shoulder midpoints.
This removes image position and apparent size, and also the travel of the body across the court.
The sequence is resampled by linear interpolation to 64 frames and joined with its frame-to-frame difference,
\begin{equation}
\mathbf{X}[:,t,j]=\big[\,\mathbf{p}'_{t,j},\;\mathbf{p}'_{t,j}-\mathbf{p}'_{t-1,j}\,\big],\qquad \mathbf{X}\in\mathbb{R}^{4\times64\times17},
\label{eq:input}
\end{equation}
with a zero difference in the first frame.

\subsection{Spatio-Temporal Graph Network}
The reference classifier is a compact ST-GCN~\cite{stgcn} of six blocks.
Joints are the nodes of a graph whose edges $\mathbf{A}$ are the bones of the COCO skeleton with two additional nose-to-shoulder links.
Block $l$ maps features $\mathbf{F}^{(l)}\in\mathbb{R}^{C_l\times T_l\times17}$ by a $1{\times}1$ convolution with weights $\mathbf{W}^{(l)}$ and aggregation over the graph,
\begin{equation}
\mathbf{H}^{(l)}_{t}=\big(\mathbf{W}^{(l)}\mathbf{F}^{(l)}_{t}\big)\hat{\mathbf{A}},\qquad
\hat{\mathbf{A}}=\mathbf{D}^{-\frac12}(\mathbf{A}+\mathbf{I})\mathbf{D}^{-\frac12},
\label{eq:gcn}
\end{equation}
with $\mathbf{D}$ the degree matrix of $\mathbf{A}+\mathbf{I}$.
Batch normalisation~\cite{bn}, a rectifier, a temporal convolution of width nine over frames, $\mathcal{T}$, and a residual connection~\cite{resnet} follow,
\begin{equation}
\mathbf{F}^{(l+1)}=\mathrm{ReLU}\Big(\mathcal{T}\big(\mathrm{ReLU}(\mathrm{BN}(\mathbf{H}^{(l)}))\big)+\mathcal{R}(\mathbf{F}^{(l)})\Big),
\label{eq:block}
\end{equation}
where $\mathcal{R}$ is the identity or, when the shape changes, a $1{\times}1$ convolution; the first block has none.
Temporal strides of two in blocks 3 and 5 reduce 64 frames to 16 (Table~\ref{tab:layers}).
Global average pooling and a linear layer give the class scores, and a softmax the probabilities.
One network is trained per task.

\begin{table}[!t]
\centering
\caption{Network layers. Output size is channels $\times$ frames $\times$ joints.}
\label{tab:layers}
\footnotesize
\begin{tabular}{@{}lccr@{}}
\toprule
Stage & Output size & Stride & Parameters \\
\midrule
Input batch norm & 4$\times$64$\times$17 & -- & 136 \\
Block 1 & 32$\times$64$\times$17 & 1 & 9{,}536 \\
Block 2 & 32$\times$64$\times$17 & 1 & 10{,}432 \\
Block 3 & 64$\times$32$\times$17 & 2 & 41{,}536 \\
Block 4 & 64$\times$32$\times$17 & 1 & 41{,}344 \\
Block 5 & 128$\times$16$\times$17 & 2 & 164{,}992 \\
Block 6 & 128$\times$16$\times$17 & 1 & 164{,}608 \\
Global average pool & 128 & -- & 0 \\
Linear classifier & 6 & -- & 774 \\
\midrule
Total (stroke model) & & & 433{,}358 \\
\bottomrule
\end{tabular}
\end{table}

\subsection{Comparison Models}
\label{sec:models}
Further skeleton models answer whether the graph, or a particular architecture, matters.
All receive the information in~\eqref{eq:input} and are trained identically (Table~\ref{tab:models}).
The \emph{bone stream} feeds the same ST-GCN with bone vectors $\mathbf{q}_{t,j}=\mathbf{p}'_{t,j}-\mathbf{p}'_{t,\pi(j)}$, where $\pi(j)$ is the parent of joint $j$, and their differences; the \emph{two-stream} model averages the class probabilities of the joint and bone networks~\cite{agcn}.
The graph-free models treat the values of all joints in a frame as one vector: a temporal convolutional network, a bidirectional LSTM~\cite{lstm}, a Transformer encoder~\cite{transformer} and a multilayer perceptron on the flattened clip.
The sizes were set once, at a similar order of magnitude, and none was tuned.

\begin{table*}[!t]
\centering
\caption{Skeleton models. All read the same clips, use the same folds and are trained with the settings of Table~\ref{tab:hyper}; parameter counts and inference times are in Table~\ref{tab:cost}.}
\label{tab:models}
\footnotesize
\setlength{\tabcolsep}{4pt}
\begin{tabular}{@{}llll@{}}
\toprule
Model & Input per frame & Core & How time is modelled \\
\midrule
ST-GCN & joints, velocities & 6 graph blocks, 32--128 channels, fixed $\hat{\mathbf{A}}$ & convolution of width 9 \\
ST-GCN, learned offset & joints, velocities & as above with $\hat{\mathbf{A}}+\mathbf{B}^{(l)}$, $\mathbf{B}^{(l)}$ learned from zero & convolution of width 9 \\
ST-GCN, identity adjacency & joints, velocities & as above with $\mathbf{I}$ for $\hat{\mathbf{A}}$: joints never mix & convolution of width 9 \\
ST-GCN, bone stream & bone vectors and velocities & as ST-GCN & convolution of width 9 \\
Two-stream ST-GCN & both of the above & mean of the two probability vectors & as above \\
Temporal CNN & all joints as 68 channels & 5 residual 1D convolution layers, 64--128 channels & convolution of width 9 \\
BiLSTM & all joints as one vector & 2 bidirectional layers, 96 units per direction & recurrence, mean over frames \\
Transformer & all joints as one vector & 4 encoder layers, 96 dimensions, 4 heads, learned positions & self-attention, mean over frames \\
MLP & flattened clip & 2 hidden layers of 96 units, dropout 0.3 & one weight per frame and value \\
\bottomrule
\end{tabular}
\end{table*}

\subsection{Audit Controls}
\label{sec:controls}
Each control removes one source of information or tests one explanation.
A high score under a control shows that the removed information was not needed.

\subsubsection{Image Borders}
The first frame of a clip is downscaled to $64{\times}48$ pixels, and only the ten columns at each side are kept, giving $\mathbf{b}_i\in\mathbb{R}^{2880}$: $48\times20$ pixels in three colours.
Each value is standardised with the mean and deviation of the training fold, giving $\mathbf{z}_i$, and a logistic regression is fitted,
\begin{equation}
\min_{\mathbf{w},w_0}\;\tfrac12\lVert\mathbf{w}\rVert_2^2+C\sum_i \alpha_{g_i}\,\mathrm{CE}\big(g_i,\sigma(\mathbf{w}^{\top}\mathbf{z}_i+w_0)\big),
\label{eq:probe}
\end{equation}
with $C=0.01$, $\sigma$ the logistic function, $\mathrm{CE}$ the cross-entropy and $\alpha_g$ proportional to the inverse frequency of group $g$.
It receives no skeleton, no motion and, in most of the picture, no player.
The claim rests on that last point, so it is checked: people are detected in the first frame, and the control is refitted and tested on only those clips in which no confident keypoint of any detected person, player or bystander, falls in the kept columns.

\subsubsection{Chance, Settings and Regions}
The group labels are permuted among subjects \Permutations\ times, all clips of a subject keeping one label, and the control is refitted each time.
Widths of 4, 7, 10 and 13 columns are crossed with $C\in\{0.001,0.01,0.1\}$.
To see what is read, the control is restricted to the left or right strip, to the top, middle or bottom third, to greyscale, or to the mean colour of the strips alone.

\subsubsection{Non-Visual Cues}
Further logistic regressions use the number of frames of a clip; seven median 2D segment lengths in torso units, which describe body proportions and viewpoint without motion; and nine hand-crafted motion features of the original pipeline.

\subsubsection{Motion and Structure}
The \emph{single-frame} model trains on one randomly drawn frame per clip, repeated in time, and averages the predictions of eight evenly spaced frames at test time.
\emph{Shuffled frames} permutes the frame order in training and test, without velocity; it is compared with \emph{positions only}, from which it differs only in order.
\emph{No augmentation} drops the augmentation.
With \emph{permuted labels} the ST-GCN is trained on randomly reassigned labels and scored against them.

\subsubsection{Files}
Every frame of every RGB video is decoded and hashed, and two files are listed when they share at least half of their frames pixel for pixel.

\subsection{Explaining Predictions}
\label{sec:explain}
For the ST-GCN and the temporal CNN of the first seed, each held-out clip is evaluated again with one part removed, in the manner of occlusion analysis~\cite{zeiler}.
Occluding joint $j$ replaces its trajectory by the mean position of that joint in the training fold, and occluding a time window replaces one eighth of the clip by the mean pose of the clip.
The importance of the part is the fall in the probability of the true class $y$, in points,
\begin{equation}
I_j(i)=100\,\big[f_\theta(\mathbf{X}_i)_{y}-f_\theta(\mathbf{X}_i^{(-j)})_{y}\big],
\label{eq:occl}
\end{equation}
averaged over the clips of a class, where $\mathbf{X}_i^{(-j)}$ is the input with part $j$ removed.
For the border probe we show the mean absolute weight of each pixel over the five folds.

\subsection{Audit Procedure}
Algorithm~\ref{alg:audit} states the steps in a form that applies to any dataset whose label belongs to persons.

\begin{algorithm}[!t]
\caption{Audit of a person-level label}
\label{alg:audit}
\footnotesize
\begin{algorithmic}[1]
\Require videos $\{\mathbf{V}_i\}$, subjects $s(i)$, labels $g(s)$
\State split the subjects into folds, stratified by $g$
\State train the intended model; record accuracy $a$ on unseen subjects
\State keep only image regions that exclude the target person
\State train a linear probe on them, same folds; record accuracy $b$
\State refit on clips with no detected person in those regions
\State permute $g$ among subjects for the chance distribution of $b$
\State repeat within each recording place and across probe settings
\State hash all frames; list files that share content
\If{$b$ exceeds its chance distribution}
  \State report $b$ next to $a$
  \State do not read $a$ as a property of the person's behaviour
\EndIf
\end{algorithmic}
\end{algorithm}

\section{Experimental Setup}
\label{sec:setup}

\subsection{Implementation and Training}
All networks are trained from scratch in PyTorch~\cite{pytorch} on one consumer graphics card (NVIDIA RTX 5080), with Adam~\cite{adam}, a cosine learning-rate schedule~\cite{sgdr} without restarts and a cross-entropy loss weighted by inverse class frequency~\cite{cbloss}.
Augmentation crops 85--100\% of the clip in time, mirrors the skeleton, swapping left and right joints, and adds Gaussian noise to the coordinates.
Table~\ref{tab:hyper} lists all settings.
They come from the pipeline of the original repository and were used unchanged for every model; no model was tuned on any fold.

\begin{table}[!t]
\centering
\caption{Settings shared by all networks, and those of the border probe.}
\label{tab:hyper}
\footnotesize
\begin{tabular}{@{}ll@{}}
\toprule
Setting & Value \\
\midrule
Detector and pose & YOLOX-tiny, RTMPose-s; threshold 0.3 \\
Input & 4 channels, 64 frames, 17 joints \\
Optimiser & Adam, rate $10^{-3}$, weight decay $10^{-4}$ \\
Schedule & cosine over 80 epochs, no restarts \\
Batch size & 32, incomplete batch dropped \\
Loss & cross-entropy, inverse class frequency \\
Temporal crop & 85--100\% of the clip \\
Mirroring & probability 0.5 \\
Coordinate noise & $\sigma=0.02$ torso lengths \\
Seeds & 0, 1, 2 for every network and fold \\
Folds & 5, by subject, split seed 42 \\
\midrule
Probe input & first frame at $64{\times}48$, 10 columns a side \\
Probe & logistic regression, $C=0.01$, balanced \\
\bottomrule
\end{tabular}
\end{table}

\subsection{Metrics}
The main measure is per-clip accuracy on the held-out subjects, computed per fold and averaged over seeds; tables give the mean and standard deviation over the five folds.
The latter describes spread and is not an unbiased variance estimate~\cite{bengio}.
For the classes we report balanced accuracy, the mean of the per-class recalls, and the macro F1 score, the mean over classes $c$ of
\begin{equation}
\mathrm{F1}_c=\frac{2\,\mathrm{TP}_c}{2\,\mathrm{TP}_c+\mathrm{FP}_c+\mathrm{FN}_c},
\label{eq:f1}
\end{equation}
with TP, FP and FN the true positives, false positives and false negatives.
For the group task we add the area under the ROC curve (AUC)~\cite{fawcett}, computed over clips and, with the mean probability of each player's clips, over players, and the number of players with most of their clips classified correctly.

\subsection{Statistical Procedure}
Subjects and not clips are the independent units~\cite{hurlbert}.
For two models $u$ and $v$, the difference is computed per clip from the seed-averaged correctness $r_i$,
\begin{equation}
\Delta_{u,v}=\frac1N\sum_{i=1}^{N}\big(r_i^{u}-r_i^{v}\big),
\label{eq:delta}
\end{equation}
and given a 95\% percentile interval from 10{,}000 resamples of subjects with replacement.
An interval that excludes zero is read as a difference; the intervals are not corrected for multiple comparisons.
The logistic regressions are deterministic.

\subsection{Read-Out Rules}
The figure we report is the accuracy after the last epoch, $a_k(80)$, which uses no test information.
Three other rules are applied to the same stored histories: the mean of the last ten epochs; the epoch chosen from the curves of the other four folds; and the best epoch on the test fold itself, $\max_e a_k(e)$, which the original pipeline had reported.

\subsection{Reproducibility}
The ancillary files hold the scripts, the accuracy of every run after every epoch, the class probabilities of every clip and the list of duplicates.
Table~\ref{tab:subjects} in the appendix gives the held-out subjects of each fold.

\section{Results}
\label{sec:results}

\begin{figure*}[!t]
\centering
\includegraphics[width=\textwidth]{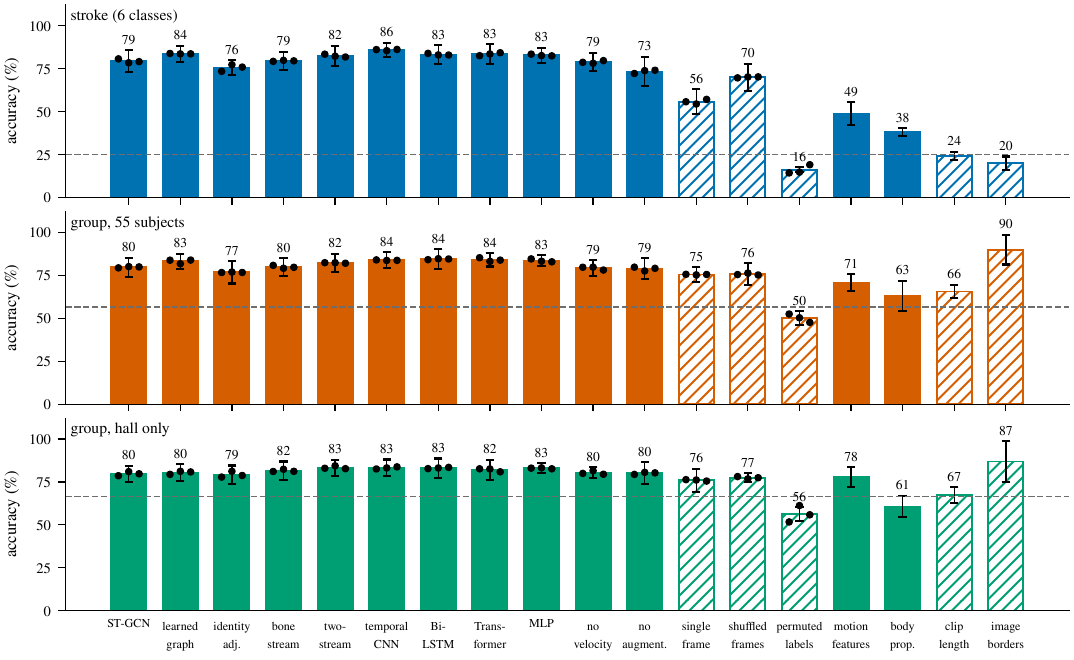}
\caption{Accuracy of every model and input on unseen players after the last epoch: mean over folds, with one standard deviation over folds (bars) and the individual seeds (dots). Hatched bars are controls that withhold motion, order, labels or the player. The dashed line is the majority class.}
\label{fig:models}
\end{figure*}

Table~\ref{tab:main} holds all accuracies, and Fig.~\ref{fig:models} shows them side by side.
The results are presented by research question, with qualitative examples and the computational cost at the end.

\begin{table*}[!t]
\centering
\caption{Five-fold subject-disjoint accuracy (\%) after the last epoch: mean $\pm$ standard deviation over folds, networks averaged over three seeds. $\Delta$ is the difference in pooled per-clip accuracy from the first row, in points, with a 95\% interval from 10{,}000 resamples of subjects.}
\label{tab:main}
\scriptsize
\setlength{\tabcolsep}{4pt}
\begin{tabular}{@{}l cc cc cc@{}}
\toprule
 & \multicolumn{2}{c}{Stroke, \NSubj\ subjects} & \multicolumn{2}{c}{Group, \NSubj\ subjects} & \multicolumn{2}{c}{Group, hall only (\NHallSubj)} \\
\cmidrule(lr){2-3}\cmidrule(lr){4-5}\cmidrule(l){6-7}
Model or input & Accuracy & $\Delta$ & Accuracy & $\Delta$ & Accuracy & $\Delta$ \\
\midrule
\multicolumn{7}{@{}l}{\emph{Graph networks (three seeds)}} \\
ST-GCN, fixed skeleton graph & 79.4$\,\pm\,$6.4 & -- & 79.7$\,\pm\,$5.5 & -- & 79.8$\,\pm\,$4.6 & -- \\
Learned graph offset added & 83.6$\,\pm\,$4.6 & +4.4 [+2.6, +6.1] & 83.1$\,\pm\,$4.4 & +3.5 [+0.9, +6.1] & 80.4$\,\pm\,$4.8 & +0.6 [$-$1.9, +3.1] \\
Identity adjacency & 75.5$\,\pm\,$4.4 & $-$3.7 [$-$5.4, $-$2.0] & 76.7$\,\pm\,$6.5 & $-$3.0 [$-$6.8, +0.6] & 79.2$\,\pm\,$5.3 & $-$0.7 [$-$3.6, +2.3] \\
ST-GCN on bone vectors & 79.5$\,\pm\,$5.3 & +0.2 [$-$1.7, +2.1] & 79.8$\,\pm\,$5.0 & +0.2 [$-$2.9, +3.1] & 81.5$\,\pm\,$5.3 & +1.6 [$-$1.5, +4.8] \\
Two-stream ST-GCN (joint + bone) & 82.4$\,\pm\,$5.9 & +3.1 [+2.0, +4.2] & 82.2$\,\pm\,$5.3 & +2.5 [+0.5, +4.5] & 83.3$\,\pm\,$4.7 & +3.5 [+1.1, +5.8] \\
\midrule
\multicolumn{7}{@{}l}{\emph{Graph-free networks (three seeds)}} \\
Temporal CNN, no graph & 85.9$\,\pm\,$4.1 & +6.6 [+4.6, +8.8] & 83.7$\,\pm\,$4.5 & +4.2 [+1.3, +7.0] & 83.1$\,\pm\,$4.9 & +3.3 [+0.4, +6.2] \\
BiLSTM, two layers & 83.2$\,\pm\,$5.5 & +4.0 [+2.0, +6.0] & 84.4$\,\pm\,$5.9 & +4.8 [+2.1, +7.6] & 83.1$\,\pm\,$5.5 & +3.3 [+0.4, +6.1] \\
Temporal Transformer & 83.4$\,\pm\,$5.7 & +4.2 [+2.1, +6.3] & 84.0$\,\pm\,$3.9 & +4.4 [+1.7, +7.2] & 82.0$\,\pm\,$5.8 & +2.1 [$-$0.7, +5.1] \\
MLP on the flattened clip & 82.8$\,\pm\,$4.4 & +3.5 [+1.4, +5.7] & 83.5$\,\pm\,$3.1 & +3.8 [+1.1, +6.5] & 82.9$\,\pm\,$3.0 & +3.1 [+0.2, +6.1] \\
\midrule
\multicolumn{7}{@{}l}{\emph{Ablations of the ST-GCN}} \\
Positions only (no velocity) & 78.8$\,\pm\,$5.5 & $-$0.5 [$-$1.9, +0.8] & 79.1$\,\pm\,$4.6 & $-$0.6 [$-$2.2, +0.9] & 80.3$\,\pm\,$3.2 & +0.5 [$-$1.6, +2.7] \\
No augmentation & 73.3$\,\pm\,$8.5 & $-$6.1 [$-$10.7, $-$2.1] & 78.7$\,\pm\,$6.1 & $-$1.0 [$-$3.6, +1.4] & 80.0$\,\pm\,$6.4 & +0.3 [$-$3.1, +3.5] \\
\midrule
\multicolumn{7}{@{}l}{\emph{Controls on the input and the labels}} \\
Single frame & 55.7$\,\pm\,$7.2 & $-$23.5 [$-$27.5, $-$19.5] & 75.4$\,\pm\,$4.2 & $-$4.2 [$-$8.1, $-$0.6] & 76.0$\,\pm\,$6.7 & $-$4.0 [$-$8.1, $-$0.2] \\
Shuffled frames, positions only & 70.0$\,\pm\,$7.7 & $-$9.3 [$-$12.3, $-$6.4] & 75.6$\,\pm\,$6.4 & $-$4.0 [$-$7.4, $-$0.7] & 77.4$\,\pm\,$2.7 & $-$2.3 [$-$5.6, +1.1] \\
Permuted labels & 16.1$\,\pm\,$1.5 & -- & 50.1$\,\pm\,$4.0 & -- & 56.3$\,\pm\,$4.1 & -- \\
\midrule
\multicolumn{7}{@{}l}{\emph{Logistic regression}} \\
Nine motion features & 48.8$\,\pm\,$6.7 & $-$30.6 [$-$34.5, $-$26.9] & 70.7$\,\pm\,$4.9 & $-$9.0 [$-$15.7, $-$2.4] & 77.8$\,\pm\,$5.7 & $-$2.4 [$-$7.6, +2.8] \\
Body proportions & 38.2$\,\pm\,$2.1 & $-$40.9 [$-$44.8, $-$36.8] & 63.0$\,\pm\,$8.9 & $-$16.5 [$-$23.6, $-$9.8] & 60.6$\,\pm\,$6.3 & $-$18.9 [$-$25.9, $-$12.1] \\
Clip length & 24.2$\,\pm\,$2.3 & $-$55.0 [$-$58.5, $-$51.4] & 65.6$\,\pm\,$3.9 & $-$14.1 [$-$21.7, $-$6.4] & 67.2$\,\pm\,$4.6 & $-$12.8 [$-$21.0, $-$4.3] \\
Image borders, no player & 19.8$\,\pm\,$4.0 & $-$59.2 [$-$62.8, $-$55.5] & 89.9$\,\pm\,$8.7 & +10.1 [+3.4, +16.7] & 86.9$\,\pm\,$11.8 & +7.1 [$-$1.0, +15.3] \\
\midrule
Majority class & 25.0 &  & 56.4 &  & 66.6 & \\
\bottomrule
\end{tabular}
\end{table*}

\subsection{Q1: The Group Label Without the Player}
\label{sec:q1}
\begin{figure}[!t]
\centering
\includegraphics[width=\columnwidth]{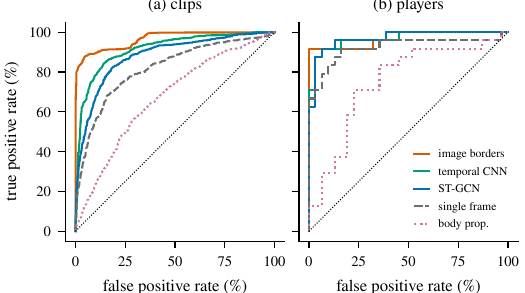}
\caption{ROC curves of the group task, (a) over clips and (b) over players, from held-out probabilities averaged over seeds. The image-border probe never sees the player.}
\label{fig:roc}
\end{figure}

The image borders predict the group of an unseen player with \AccBackgroundSkill$\pm$\SdBackgroundSkill\% accuracy (95\% interval over subjects \CiLoBackgroundSkill--\CiHiBackgroundSkill\%) and a balanced accuracy of \BalBackgroundSkill\%, against a majority level of \MajSkill\%.
Taking the majority of a subject's clips, \RightBackgroundSkill\ of \NSubj\ players are assigned correctly.
This is higher than the accuracy of every network we trained on the player's skeleton.
The lead over the ST-GCN is \DiffBackgroundSkill\ points [\LoBackgroundSkill, \HiBackgroundSkill]; over the best skeleton network, the BiLSTM, it is \DiffBgVsLstm\ points [\LoBgVsLstm, \HiBgVsLstm], an interval that includes zero.
The safe statement is therefore that the borders match the best skeleton model: the accuracy that these models reach on the group can be reached without seeing the player.
Table~\ref{tab:groupmetrics} and Fig.~\ref{fig:roc} add the ranking view.
Over clips, the area under the ROC curve is \AucBackground\% for the borders and at most \AucLstm\% for the networks.
Over players the two are close, \SubjAucBackground\% against \SubjAucFull\% for the ST-GCN, and the networks place between \PlayersBone\ and \PlayersMlp\ players correctly.

\begin{table*}[!t]
\centering
\caption{Group task, all \NSubj\ subjects: pooled per-clip accuracy (Acc.), balanced accuracy (Bal.), area under the ROC curve over clips (AUC) and over players (Player AUC, mean probability per player), all in \%, and players with more than half of their clips correct. Networks are averaged over three seeds.}
\label{tab:groupmetrics}
\footnotesize
\begin{tabular}{@{}lccccc@{}}
\toprule
Model or input & Acc. & Bal. & AUC & Player AUC & Players \\
\midrule
ST-GCN & 79.7 & 79.2 & 86.4 & 96.2 & 50/55 \\
ST-GCN, bone & 79.8 & 79.0 & 86.6 & 94.8 & 47/55 \\
Two-stream ST-GCN & 82.2 & 81.5 & 88.7 & 95.9 & 50/55 \\
Temporal CNN & 83.8 & 83.7 & 90.5 & 96.2 & 50/55 \\
BiLSTM & 84.5 & 84.5 & 90.6 & 96.1 & 51/55 \\
Transformer & 84.0 & 84.0 & 90.0 & 96.7 & 51/55 \\
MLP & 83.5 & 83.2 & 88.9 & 96.5 & 52/55 \\
Single frame & 75.4 & 75.2 & 81.4 & 92.2 & 48/55 \\
Body proportions & 63.1 & 63.2 & 67.1 & 74.9 & 39/55 \\
Clip length & 65.6 & 65.8 & 70.9 & 84.3 & 42/55 \\
Image borders, no player & 89.7 & 89.7 & 96.6 & 97.0 & 50/55 \\
\bottomrule
\end{tabular}
\end{table*}

\subsubsection{Four checks}
\textit{People in the borders.} A detected person, the player or a bystander, reaches the ten columns of the first frame in \InBorderWide\ of \NClips\ clips.
Fitting and testing the control on the other \NClearWideSkill\ clips alone gives \AccClearWideSkill\%.
With four columns a person reaches them in \InBorderNarrow\ clips, and the control on the remaining \NClearNarrowSkill\ gives \AccClearNarrowSkill\%.
The accuracy does not rest on the people that the detector can find.

\textit{Chance.} Over \Permutations\ random assignments of subjects to groups, the control averages \PermMeanSkill\% and never exceeds \PermMaxSkill\%.

\textit{Settings.} Over \BgSettings\ combinations of width and regularisation, accuracy lies between \BgLoSkill\% and \BgHiSkill\%.

\textit{Recording place.} The room alone cannot explain the result.
Without the \NRoom\ room subjects the control still reaches \AccBackgroundHall$\pm$\SdBackgroundHall\% (majority \MajHall\%, permuted labels at most \PermMaxHall\%), so something in the picture separates the groups within the sports hall as well.
The data do not say what: day, camera placement, lighting and the people present are candidates.
In the all-subject setting the room experts are recognised from the borders with \RecallExpRoomBackground\% recall, hall experts with \RecallExpHallBackground\% and amateurs with \RecallBegBackground\%.

\subsubsection{What the probe reads}
\begin{figure}[!t]
\centering
\includegraphics[width=\columnwidth]{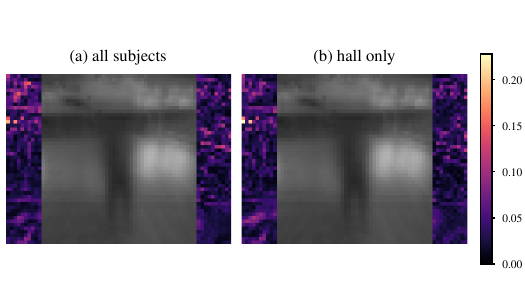}
\caption{Mean absolute weight of the border probe per pixel over the five folds, on the mean hall frame of the amateurs, (a) for all subjects and (b) for hall subjects only. Only the two strips have weights.}
\label{fig:probe}
\end{figure}

Table~\ref{tab:probe} restricts the probe to parts of its input, and Fig.~\ref{fig:probe} shows the size of its weights.
No single region is needed: the left or right strip alone gives \ProbeLeft\% or \ProbeRight\%, and the top third alone, mostly wall and ceiling, gives \ProbeTop\%.
Removing colour keeps \ProbeGrey\%.
The mean colour of the strips alone, three numbers, gives only \ProbeMeanColour\%, below the majority level.
The probe therefore reads the spatial layout of the surroundings, such as where edges, lines and structures fall in the frame, rather than overall brightness or colour.
In a room with a fixed camera that layout identifies a setup, and here the setups follow the groups.

\begin{table}[!t]
\centering
\caption{Border probe restricted to part of its input: five-fold accuracy (\%) on the group task.}
\label{tab:probe}
\footnotesize
\begin{tabular}{@{}lrcc@{}}
\toprule
Input & Values & All & Hall only \\
\midrule
Both strips & 2{,}880 & 89.9 & 86.9 \\
Left strip & 1{,}440 & 91.1 & 88.7 \\
Right strip & 1{,}440 & 90.9 & 86.1 \\
Top third & 960 & 92.0 & 89.0 \\
Middle third & 960 & 85.2 & 82.2 \\
Bottom third & 960 & 90.2 & 84.8 \\
Greyscale & 960 & 90.8 & 84.3 \\
Mean colour only & 3 & 51.9 & 57.7 \\
\bottomrule
\end{tabular}
\end{table}

As a control on the control, the same pixels predict the stroke, which every subject performs, with \AccBackgroundStroke\% against a majority level of \MajStroke\%.
The borders carry information about who was recorded where, and none about which stroke is played.

\subsection{Q2: Skeleton Models on Unseen Players}
\label{sec:q2}
\textit{Strokes.} The ST-GCN recognises the six classes of unseen players with \AccFullStroke$\pm$\SdFullStroke\% accuracy (majority class \MajStroke\%).
Every graph-free model does better: the temporal CNN reaches \AccTcnStroke\%, the Transformer \AccTransformerStroke\%, the BiLSTM \AccLstmStroke\% and even the MLP \AccMlpStroke\%, differences from the ST-GCN of \DiffTcnStroke\ [\LoTcnStroke, \HiTcnStroke], \DiffTransformerStroke\ [\LoTransformerStroke, \HiTransformerStroke], \DiffLstmStroke\ [\LoLstmStroke, \HiLstmStroke] and \DiffMlpStroke\ [\LoMlpStroke, \HiMlpStroke] points.
Among the graph networks, a learned offset on the adjacency reaches \AccAdaptiveStroke\%, bone vectors alone give \AccBoneStroke\%, and averaging the joint and bone networks gives \AccTwoStreamStroke\%.
The temporal CNN is also ahead of the learned-offset network (\DiffTcnVsAdaptive\ [\LoTcnVsAdaptive, \HiTcnVsAdaptive]), the Transformer (\DiffTcnVsTransformer\ [\LoTcnVsTransformer, \HiTcnVsTransformer]), the BiLSTM (\DiffTcnVsLstm\ [\LoTcnVsLstm, \HiTcnVsLstm]) and the MLP (\DiffTcnVsMlp\ [\LoTcnVsMlp, \HiTcnVsMlp]).
On this dataset the best stroke model we have is a plain temporal convolutional network.
Table~\ref{tab:f1models} shows that the order holds class by class in most cases.

\begin{table*}[!t]
\centering
\caption{Per-class F1 score (\%) of the stroke networks at the last epoch, pooled over folds and averaged over seeds.}
\label{tab:f1models}
\footnotesize
\begin{tabular}{@{}lcccccccc@{}}
\toprule
Class & ST-GCN & Adaptive & Bone & Two-stream & TCN & BiLSTM & Transf. & MLP \\
\midrule
Backhand & 81.6 & 87.6 & 83.4 & 85.4 & 89.5 & 86.4 & 87.0 & 85.5 \\
Forehand & 80.4 & 87.0 & 81.5 & 84.3 & 88.3 & 85.0 & 86.6 & 86.6 \\
Backhand volley & 63.2 & 68.7 & 62.5 & 67.9 & 74.0 & 72.3 & 69.8 & 72.5 \\
Forehand volley & 63.7 & 67.7 & 62.3 & 67.0 & 70.5 & 68.6 & 74.4 & 70.6 \\
Serve & 88.4 & 90.0 & 88.4 & 90.3 & 91.6 & 90.1 & 88.4 & 88.8 \\
Smash & 72.4 & 72.5 & 66.9 & 72.1 & 76.8 & 71.9 & 70.4 & 67.7 \\
\midrule
Macro F1 & 74.9 & 78.9 & 74.2 & 77.8 & 81.8 & 79.1 & 79.5 & 78.6 \\
\bottomrule
\end{tabular}
\end{table*}

\begin{figure}[!t]
\centering
\includegraphics[width=\columnwidth]{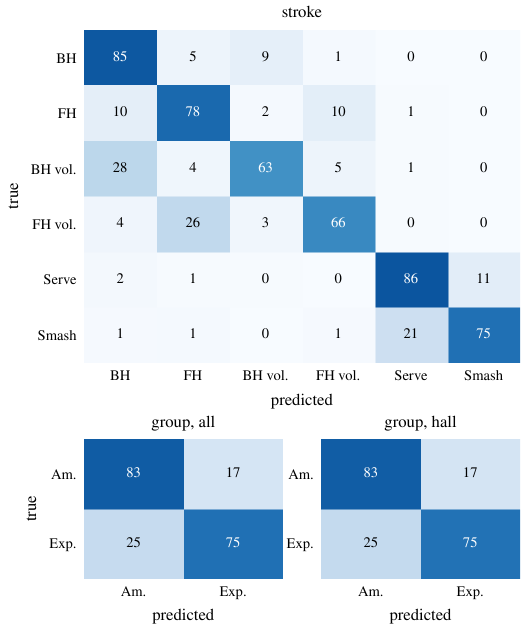}
\caption{Confusion matrices of the ST-GCN pooled over folds and averaged over seeds, in row percentages: strokes (top) and group (bottom, all subjects and hall only). BH and FH are backhand and forehand, Am.\ and Exp.\ amateur and experienced.}
\label{fig:confusion}
\end{figure}

\begin{table}[!t]
\centering
\caption{Per-class scores of the fixed-graph ST-GCN at the last epoch, pooled over folds and averaged over seeds.}
\label{tab:perclass}
\footnotesize
\begin{tabular}{@{}lcccc@{}}
\toprule
Class & Precision & Recall & F1 & Clips \\
\midrule
\multicolumn{5}{@{}l}{\emph{Stroke}} \\
\quad Backhand & 0.787 & 0.847 & 0.816 & 495 \\
\quad Forehand & 0.829 & 0.780 & 0.804 & 495 \\
\quad Backhand volley & 0.638 & 0.626 & 0.632 & 165 \\
\quad Forehand volley & 0.618 & 0.657 & 0.637 & 165 \\
\quad Serve & 0.911 & 0.859 & 0.884 & 495 \\
\quad Smash & 0.698 & 0.752 & 0.724 & 165 \\
\quad Macro average & 0.747 & 0.753 & 0.749 & 1980 \\
\multicolumn{5}{@{}l}{\emph{Group, all subjects}} \\
\quad Amateur & 0.813 & 0.831 & 0.822 & 1116 \\
\quad Experienced & 0.775 & 0.753 & 0.764 & 864 \\
\quad Macro average & 0.794 & 0.792 & 0.793 & 1980 \\
\multicolumn{5}{@{}l}{\emph{Group, hall only}} \\
\quad Amateur & 0.863 & 0.826 & 0.844 & 1116 \\
\quad Experienced & 0.688 & 0.745 & 0.716 & 576 \\
\quad Macro average & 0.775 & 0.785 & 0.780 & 1692 \\
\bottomrule
\end{tabular}
\end{table}

\textit{Errors.} Fig.~\ref{fig:confusion} and Table~\ref{tab:perclass} describe the ST-GCN.
The two volleys and the smash have the lowest F1 scores.
The network labels \BhVolleyToBh\% of backhand volleys backhand and \FhVolleyToFh\% of forehand volleys forehand, and confuses smash with serve (\SmashToServe\% of smashes) more often than the reverse (\ServeToSmash\%).
A volley differs from the ground stroke of the same side partly in position on court, which~\eqref{eq:norm} removes; this agrees with the errors but was not tested in isolation.
The same three classes are the hardest for every model in Table~\ref{tab:f1models}; they also have a third of the clips of the other classes.

\textit{Group.} The ST-GCN reaches \AccFullSkill\% (majority \MajSkill\%).
The temporal CNN, BiLSTM, Transformer and MLP reach \AccTcnSkill\%, \AccLstmSkill\%, \AccTransformerSkill\% and \AccMlpSkill\%, each above the ST-GCN with an interval that excludes zero.
None reaches the \AccBackgroundSkill\% of the border probe.
Within the hall the best network, the two-stream ST-GCN, reaches \AccTwoStreamHall\% against \AccBackgroundHall\% for the probe (\DiffBgVsTwoHall\ [\LoBgVsTwoHall, \HiBgVsTwoHall] points in favour of the probe).

\subsection{Q3: What the Skeleton Models Use}
\label{sec:q3}

\subsubsection{Motion and order}
Stroke recognition depends on motion: a single frame gives \AccStaticStroke\%, and shuffling the frame order changes accuracy by \OrderDiffStroke\ points [\OrderLoStroke, \OrderHiStroke] against the same input in order.
Dropping the velocity channel changes little, since order remains, while dropping augmentation changes accuracy by \DiffNoAugStroke\ points.
With permuted labels the network falls to \AccNullStroke\%, so the pipeline does not leak the labels.
The group task behaves differently: a single frame already gives \AccStaticSkill\% and shuffled frames \AccShuffleSkill\%, close to the \AccFullSkill\% of the full model.

\subsubsection{The skeleton graph}
Within the ST-GCN, the skeleton adjacency is better than none: replacing it with the identity changes stroke accuracy by \DiffNoGraphStroke\ points [\LoNoGraphStroke, \HiNoGraphStroke].
The fixed graph is nevertheless restrictive, since a learned offset changes it by \DiffAdaptiveStroke\ points [\LoAdaptiveStroke, \HiAdaptiveStroke].

\subsubsection{Joints and moments}
\begin{figure*}[!t]
\centering
\includegraphics[width=\textwidth]{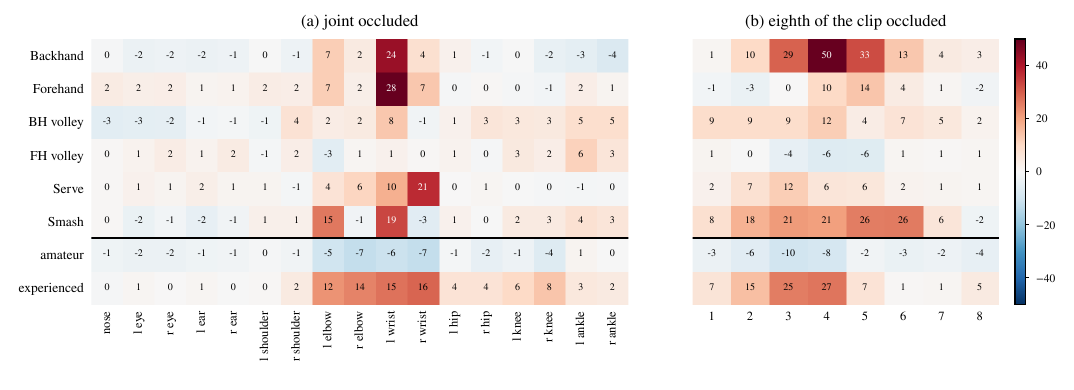}
\caption{Fall in the probability of the true class, in points, when (a) one joint or (b) one eighth of the clip is occluded, for the ST-GCN, by class of the clip. Rows above the line belong to the stroke model, rows below to the group model. Red means the part supports the correct decision, blue that removing it helps.}
\label{fig:occlusion}
\end{figure*}

\begin{figure}[!t]
\centering
\includegraphics[width=\columnwidth]{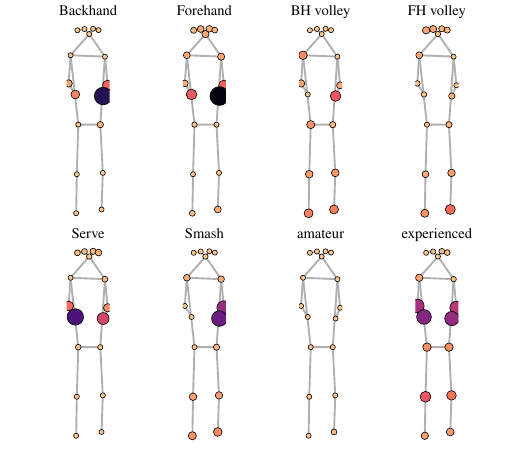}
\caption{The joint importances of Fig.~\ref{fig:occlusion}(a) drawn on the mean skeleton. Larger and darker joints matter more.}
\label{fig:skeletons}
\end{figure}

Fig.~\ref{fig:occlusion} and Fig.~\ref{fig:skeletons} show how much the probability of the true class falls when one joint or one eighth of the clip is occluded (Section~\ref{sec:explain}); the models retrained for this analysis reach \CkptAccStroke\% on strokes and \CkptAccSkill\% on the group.
For strokes the arms decide.
The \OccTopFullStroke\ matters most (\OccTopDropFullStroke\ points on average), followed by the other wrist and the elbows, and the temporal CNN agrees on the \OccTopTcnStroke.
In COCO labelling, left and right are those of the player; we did not record handedness, and whether the larger weight of one wrist reflects technique or the reliability of its estimate was not tested.
In time, the middle of the clip matters most, where the swing happens, with a peak in eighth \OccPeakWindowStroke.
Serves depend on earlier moments than smashes, which is consistent with the toss preceding the hit.
For the two volleys no single joint or window matters much, which fits their low scores: the evidence the network has for them is weak and spread out.

The group model is lopsided.
For experienced players, occluding the wrists, the elbows or the middle of the clip lowers the probability of the correct group considerably, whereas for amateurs no part matters much and some occlusions help.
The network thus treats ``amateur'' as the default and looks for particular arm movement to say ``experienced''.
That movement may be skill, but the controls below show that it is not the only thing the group can be read from.

\subsubsection{Cues for the group that are not strokes}
Body proportions alone, which say nothing about any stroke, reach \AccBodySkill\% on the group task, and the number of frames alone \AccLengthSkill\%.
Nine hand-crafted motion features reach \AccHandSkill\%.
Removing the room subjects does not lower the accuracy of the ST-GCN: on the hall subjects it is \AllModelOnHall\% when trained with everyone and \HallModelOnHall\% when trained without the room (balanced accuracy over all subjects \BalFullSkill\%, over hall subjects only \BalFullHall\%).
Skeletons are nevertheless not free of the place.
The temporal CNN recognises the experienced players recorded in the room with \RecallExpRoomTcn\% recall and those in the hall with \RecallExpHallTcn\%, and the single-frame model with \RecallExpRoomStatic\% and \RecallExpHallStatic\%; for the ST-GCN the two are closer (\RecallExpRoomFull\% and \RecallExpHallFull\%).
The pose estimator itself behaves differently in the two places: its mean keypoint confidence is \PoseScoreExpRoom\ for the room recordings and \PoseScoreExpHall\ and \PoseScoreBeg\ for experienced players and amateurs in the hall.
The eight room players may differ as players, or camera placement and estimation quality may show in the coordinates; these data cannot tell these apart.

\begin{figure*}[!t]
\centering
\includegraphics[width=\textwidth]{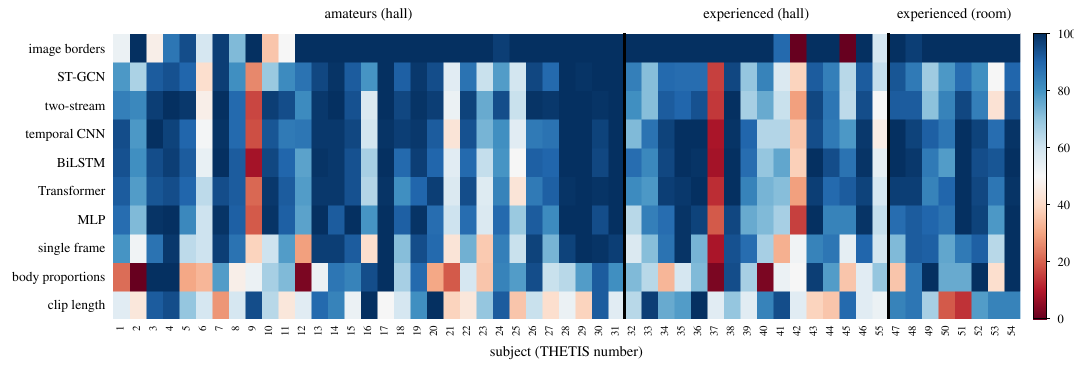}
\caption{Share of each player's clips assigned to the correct group (blue: most correct, red: most wrong), by model or input. Vertical lines separate the three combinations of group and recording place.}
\label{fig:players}
\end{figure*}

Fig.~\ref{fig:players} shows the same from the side of the players.
Of the \NSubj\ players, \PlayersAllRight\ have most of their clips classified correctly by all six network models shown in rows two to seven, and \PlayersAllWrong\ by none of them; for \PlayersNetWrongProbeRight\ of the latter the border probe is right.
The networks therefore agree closely on who is who, whatever their architecture.

\subsection{Qualitative Results}
\label{sec:qual}
The examples below were drawn at random, with a fixed seed, from the correct and from the failed held-out predictions of each category, using the mean probabilities of the three seeds.
They were not chosen by hand.

\subsubsection{Strokes}
\begin{figure*}[!t]
\centering
\includegraphics[width=\textwidth]{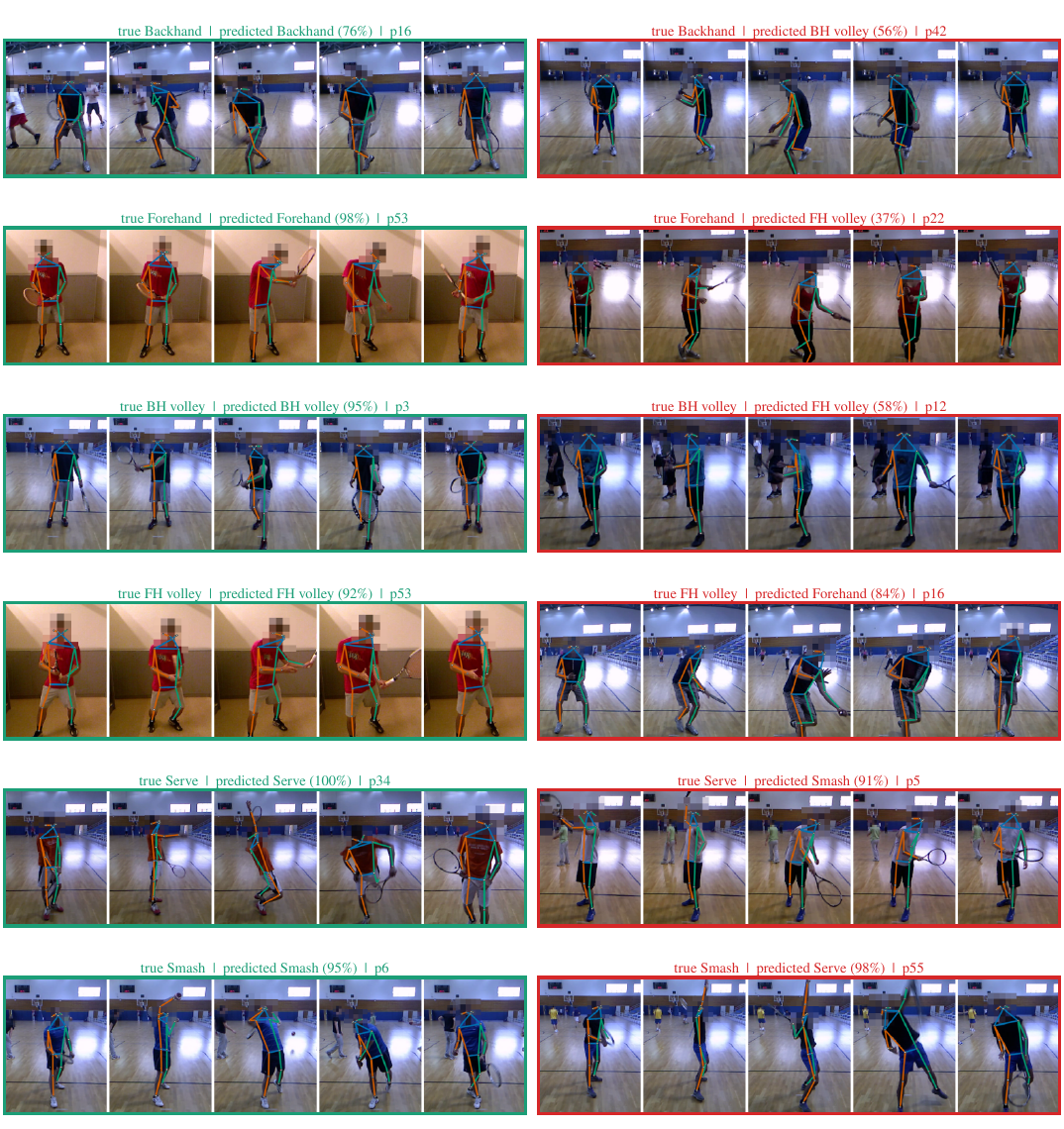}
\caption{Stroke predictions of the ST-GCN on unseen players: one correct (left, green) and one failed (right, red) example per class, five frames evenly spaced through each clip with the estimated skeleton (orange and green: the two sides, blue: head and torso links). Heads are pixelated.}
\label{fig:qualstroke}
\end{figure*}

Fig.~\ref{fig:qualstroke} shows one success and one failure per class.
The estimated skeletons follow the players closely in the hall and in the room, including during fast arm movement, so most failures are not obvious failures of pose estimation.
The errors are between strokes with similar arm paths: a backhand read as a backhand volley, a forehand as a forehand volley, one volley as the other, a forehand volley as a forehand, and serve and smash for each other, both of which are overhead strokes.
The racket, which might separate several of these cases, is not part of the skeleton.

\subsubsection{Group}
\begin{figure*}[!t]
\centering
\includegraphics[width=\textwidth]{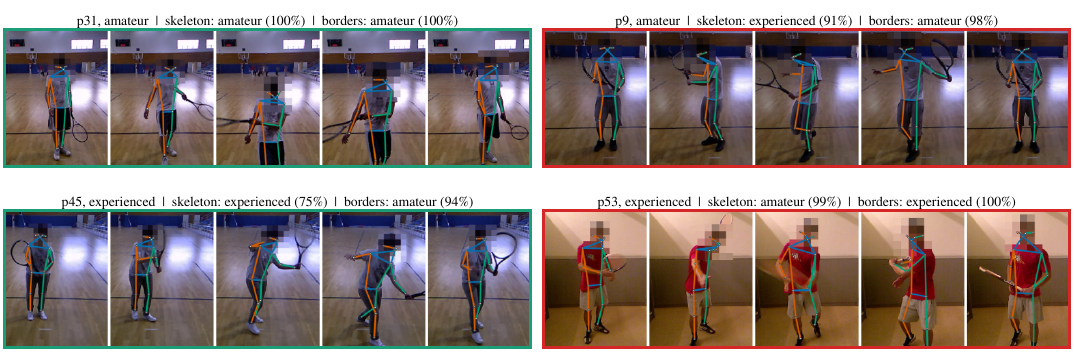}
\caption{Group predictions on unseen players. Rows: amateur and experienced clips; left (green): the skeleton network is correct; right (red): it is wrong. Titles give the prediction and probability of the skeleton network and of the border probe for the same clip.}
\label{fig:qualgroup}
\end{figure*}

Fig.~\ref{fig:qualgroup} sets the skeleton network beside the border probe on the same clips.
The two can be confidently right together, or disagree in either direction: the probe is correct where the skeleton network assigns an amateur to the experienced group, and the reverse occurs as well.
Both report high probabilities when wrong, so confidence does not tell the user which to believe.
Nothing in the frames shows a viewer how well the player performs from the background that the probe relies on.

\subsection{Q4: Read-Out Rule, Held-Out Players and Files}
\label{sec:q4}
Table~\ref{tab:rules} reads the same training histories in four ways.
Choosing the best epoch on the test fold adds \GapStroke\ points on strokes, \GapSkill\ on the group task and \GapHall\ on hall only, compared with the last epoch.
The two rules that do not look at the test fold stay within about a point of the last epoch.
The original pipeline, whose stored results our re-implementation matches to within one point, reported \OrigBestStroke\% and \OrigBestSkill\% with the best epoch, where its own last epoch reads \OrigFinalStroke\% and \OrigFinalSkill\%.

\begin{table}[!t]
\centering
\caption{The same training histories of the fixed-graph ST-GCN read in four ways (\%, three seeds, mean $\pm$ standard deviation over folds).}
\label{tab:rules}
\footnotesize
\setlength{\tabcolsep}{4pt}
\begin{tabular}{@{}lccc@{}}
\toprule
Read-out rule & Stroke & Group & Hall only \\
\midrule
Last epoch (80) & 79.4$\,\pm\,$6.4 & 79.7$\,\pm\,$5.5 & 79.8$\,\pm\,$4.6 \\
Mean of the last 10 epochs & 79.3$\,\pm\,$6.2 & 79.9$\,\pm\,$5.7 & 79.5$\,\pm\,$4.8 \\
Epoch chosen on the other folds & 78.3$\,\pm\,$6.2 & 79.4$\,\pm\,$5.6 & 79.3$\,\pm\,$4.0 \\
Best epoch on the test fold & 80.8$\,\pm\,$6.2 & 81.9$\,\pm\,$5.7 & 82.8$\,\pm\,$5.0 \\
\bottomrule
\end{tabular}
\end{table}

\begin{figure}[!t]
\centering
\includegraphics[width=\columnwidth]{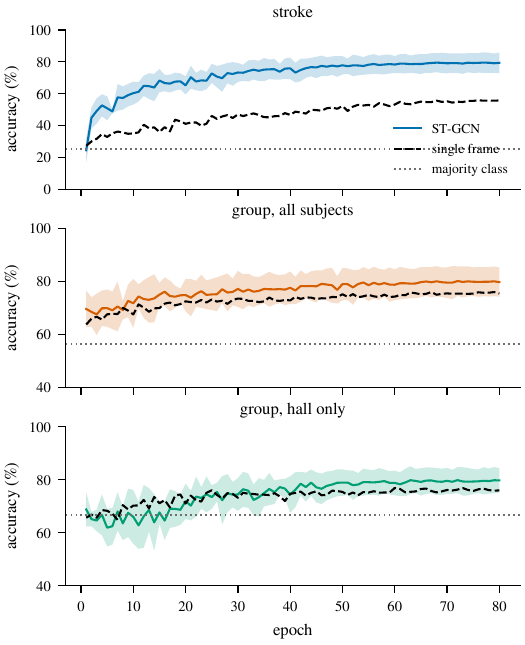}
\caption{Held-out accuracy during training, mean over folds and seeds, for the ST-GCN (with one standard deviation over folds) and the single-frame control.}
\label{fig:curves}
\end{figure}

Which players are held out matters more.
The seed-averaged stroke accuracy of single folds runs from \FoldMinStroke\% to \FoldMaxStroke\%, and group accuracy from \FoldMinSkill\% to \FoldMaxSkill\% (Table~\ref{tab:subjects}).
Averaged over folds, seeds differ far less, with a standard deviation of \SeedSdFullStroke\ points on strokes and \SeedSdFullSkill\ on the group (Table~\ref{tab:seeds}).
Fig.~\ref{fig:curves} shows that the curves level off well before the last epoch.

\subsubsection{Duplicate files}
\label{sec:dup}
\begin{figure}[!t]
\centering
\includegraphics[width=\columnwidth]{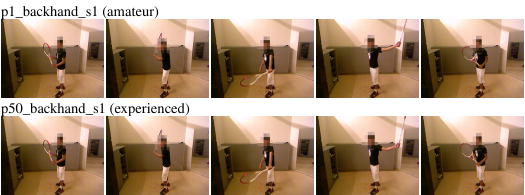}
\caption{The same recording filed under two people and both groups. Heads are pixelated.}
\label{fig:dupfig}
\end{figure}

Among \NClips\ RGB files with \NFrames\ frames, \DupPairs\ pairs share their frames (Table~\ref{tab:duplicates}).
In \DupSame\ pairs both files belong to one subject, usually as two of the three repetitions.
One pair crosses subjects and groups: \texttt{p1\_backhand\_s1}, filed under an amateur, and \texttt{p50\_backhand\_s1}, filed under an experienced player, show the same recording made in the room (Fig.~\ref{fig:dupfig}).
In the folds used here both subjects are tested together, so no duplicate links training and test data; under another split this one would.
The duplicates were left in place.

\begin{table}[!t]
\centering
\caption{Pairs of THETIS RGB files that share at least half of their decoded frames pixel for pixel.}
\label{tab:duplicates}
\scriptsize
\setlength{\tabcolsep}{3pt}
\begin{tabular}{@{}llcc@{}}
\toprule
File & File & Frames & Subject \\
\midrule
\texttt{p1\_backhand\_s1} & \texttt{p50\_backhand\_s1} & 80 / 82 & different \\
\texttt{p47\_backhand\_s2} & \texttt{p47\_backhand\_s3} & 63 / 63 & same \\
\texttt{p55\_backhand2h\_s2} & \texttt{p55\_backhand2h\_s3} & 74 / 74 & same \\
\texttt{p55\_bslice\_s2} & \texttt{p55\_bslice\_s3} & 77 / 77 & same \\
\texttt{p55\_serflat\_s2} & \texttt{p55\_serflat\_s3} & 78 / 78 & same \\
\texttt{p8\_serflat\_s2} & \texttt{p8\_serflat\_s3} & 71 / 85 & same \\
\texttt{p13\_foreflat\_s2} & \texttt{p13\_foreflat\_s3} & 109 / 109 & same \\
\texttt{p55\_foreflat\_s2} & \texttt{p55\_foreflat\_s3} & 70 / 70 & same \\
\texttt{p4\_foreopen\_s2} & \texttt{p4\_foreopen\_s3} & 72 / 71 & same \\
\texttt{p55\_foreopen\_s2} & \texttt{p55\_foreopen\_s3} & 65 / 65 & same \\
\texttt{p55\_fslice\_s2} & \texttt{p55\_fslice\_s3} & 54 / 54 & same \\
\texttt{p50\_fvolley\_s1} & \texttt{p50\_fvolley\_s2} & 45 / 45 & same \\
\bottomrule
\end{tabular}
\end{table}

\subsection{Computational Cost}
\label{sec:cost}
Table~\ref{tab:cost} gives model sizes and inference times.
Pose estimation, at about \PoseMs\ seconds per clip as run here with three processes side by side, dominates the cost by orders of magnitude; the classifiers that follow it take milliseconds.
The border probe needs one small frame and one inner product.
A control of this kind costs almost nothing compared with the model it is meant to check.

\begin{table}[!t]
\centering
\caption{Size and inference time on one RTX 5080. Times are medians in milliseconds for one clip and for a batch of 256 clips; pose estimation is the measured extraction time divided by the number of clips.}
\label{tab:cost}
\footnotesize
\begin{tabular}{@{}lrrr@{}}
\toprule
Model & Parameters & 1 clip & 256 clips \\
\midrule
ST-GCN & 433{,}358 & 1.50 & 6.5 \\
ST-GCN{,} learned offset & 435{,}092 & 1.55 & 6.5 \\
Temporal CNN & 432{,}142 & 1.06 & 1.0 \\
BiLSTM & 351{,}502 & 0.48 & 1.2 \\
Transformer & 312{,}814 & 1.03 & 1.6 \\
MLP & 427{,}918 & 0.25 & 0.3 \\
\midrule
Pose estimation{,} per clip & -- & 459 & -- \\
Border probe & 2{,}881 & $<$0.01 & -- \\
\bottomrule
\end{tabular}
\end{table}

\section{Discussion}
\label{sec:discussion}

\subsection{Answers to the Questions}
\textit{Q1.} Yes. Over all subjects, the edges of one small frame predict the group of an unseen player as accurately as the best skeleton model or better, also when no detected person is in them, and they do so by the layout of the surroundings. Within the sports hall the edges still reach \AccBackgroundHall\%, although the margins over the skeleton models there are not clearly different from zero.
\textit{Q2.} Skeleton models recognise the stroke of unseen players with \AccFullStroke\% to \AccTcnStroke\% accuracy, and on this amount of data every graph-free model beats the fixed-graph network.
\textit{Q3.} Stroke recognition rests on the motion of the arms in the middle of the clip. Group accuracy is largely available from a single pose, and body proportions and clip length carry part of it.
\textit{Q4.} Selecting the epoch on the test fold adds 1--3 points; the choice of held-out players moves single folds by far more; and the files contain duplicates, one across the two groups.

\subsection{What the Group Label Can Support}
A high accuracy on the THETIS group does not by itself show that a model has learned anything about tennis.
For any input that contains the scene, such as the RGB frames, a shortcut is available that matches or exceeds what the skeleton offered in our experiments.
We did not test the depth maps, the silhouettes or the Kinect skeletons of the dataset, and we did not re-implement earlier studies of expertise on it~\cite{tsatiris}, so we make no claim about their results.
They could be checked in the same way, by asking what the input shows when the player is taken away.

For 2D skeletons the situation is less direct.
The background is not an input, and removing the room subjects did not lower the accuracy of the ST-GCN, although other skeleton models recognise the room players more readily than the hall players.
But the groups also differ in recording sessions, in prior demonstration by an instructor~\cite{thetis} and possibly in age, build or clothing, none of which the dataset lets us separate from skill.
Our own earlier reading of about 80\% as skill recognition is therefore withdrawn.
What remains is that the network tells the two THETIS groups apart.

\subsection{Relation to Earlier Results}
The stroke accuracies reported here are not comparable with the published ones in Table~\ref{tab:thetiswork}: we use six merged classes of 2D skeletons with players held out, while others use 12 classes, other inputs or splits that do not state whether players repeat.
Studies on the RGB videos that split by video rather than by player deserve particular care, since the scene and the person can then be shared between training and test data, and the dataset contains duplicated recordings.
The finding that backgrounds carry class information agrees with what has been reported for object and action datasets~\cite{noisesignal,resound,dancemall}.
It differs in one respect: here the leak concerns a property of the person, so holding out people does not remove it.

\subsection{Why the Graph Network Is Not the Strongest}
The comparison is between particular models of particular sizes, trained with settings that were not tuned for any of them, and it should not be read as a ranking of architectures.
Within this scope, the fixed adjacency restricts which joints a block can combine to neighbouring ones, while the graph-free models mix all joints from the first layer, and a learned offset recovers part of the difference.
With a few thousand clips of 17 joints, a plain model over all coordinates is a strong baseline that work on this dataset should include.
Stronger graph networks with adaptive topology~\cite{agcn,ctrgcn}, or pretrained motion encoders~\cite{motionbert}, may well change the order.

\subsection{Recommendations}
For users of THETIS:
\begin{enumerate}
\item do not report the amateur and experienced groups as skill recognition without a control of the kind used here;
\item split by subject and publish the folds;
\item remove or group the duplicated files;
\item report the accuracy after a fixed number of epochs, or select on data separate from the test players;
\item include a graph-free baseline next to graph networks.
\end{enumerate}
For those who build such datasets: record the groups in the same places and sessions, in an interleaved order; store the place and date of every recording; and rate performances, not only people.
A background-only model takes seconds to run and would have revealed this problem.

\subsection{Limitations}
The audit covers one dataset and, of its modalities, the RGB videos.
The room of each subject was assigned by looking at the images and confirmed by clustering, not taken from records of the authors.
The border probe uses the first frame; the person check relies on a detector, which can miss a person, and does not cover rackets or shadows.
Why the groups differ within the hall is unknown.
The network settings come from a pipeline developed on a split whose subjects reappear in the folds, no model was tuned, and there is no nested cross-validation.
One fixed partition into folds was used, and the intervals are not corrected for the number of comparisons.
Occlusion describes the trained models, not tennis technique, and replacing a joint by a mean creates inputs that do not occur naturally.
Handedness is not recorded.

\subsection{Ethics}
THETIS was recorded to support research, and an audit of one of its uses does not diminish that purpose.
The frames shown here come from the public videos, with detected heads pixelated; they are included because the finding is about what the pictures contain.
A classifier of these groups should not be used to rank players.

\subsection{Future Work}
A usable estimate of skill needs ratings of individual swings, as in action quality datasets~\cite{mtlaqa,finediving}, collected so that rating and recording conditions are independent.
Nearer steps are to apply the same probe to the depth and silhouette data of THETIS and to other sport datasets with person-level labels, to repeat the model comparison on a larger benchmark, and to add the racket to the skeleton, which the stroke errors suggest would help.

\section{Conclusion}
\label{sec:conclusion}
We audited the use of THETIS for recognising tennis strokes and player groups from video, on unseen players.
The group of a player can be predicted from the edges of one video frame with \AccBackgroundSkill\% accuracy, higher than the best of nine skeleton models (\AccLstmSkill\%) although the margin over that model is not clearly different from zero; within the main hall alone it is still \AccBackgroundHall\%.
The group is entangled with how and where the data were recorded, so accuracy on it should not be reported as skill recognition without a control.
Stroke recognition does not share the problem: it is uninformative from the borders, depends on the motion of the arms, and reaches \AccTcnStroke\% with a small temporal network on skeletons, above the \AccFullStroke\% of the graph network.
The files also contain duplicated recordings that a split by video would leak across.
A model that sees only what should not matter is a cheap first test for any label that belongs to a person.

\section*{Data and Code Availability}
The THETIS videos are distributed by their authors at \url{https://github.com/THETIS-dataset/dataset} (we used commit \texttt{2c68a94}) and are not redistributed here.
The ancillary files of this paper contain the training, control and analysis scripts, the accuracy of every run after every epoch, the class probabilities of every clip after the last epoch, and the list of duplicate files.
The scripts import the pose-extraction, data-loading and network modules of \url{https://github.com/rizalfanex/SkillEye} at commit \texttt{1ed0b50}.

\appendices
\section{Held-Out Subjects and Seeds}
\label{sec:appendix}
Table~\ref{tab:subjects} lists the held-out subjects of each fold, produced by the split function of the original pipeline with seed 42, and Table~\ref{tab:seeds} gives the results of each seed.

\begin{table*}[!t]
\centering
\caption{Held-out subjects (THETIS numbering) of each fold and the accuracy (\%) of the fixed-graph ST-GCN, three-seed mean. Hall only removes the eight subjects recorded in the room from training and test data.}
\label{tab:subjects}
\footnotesize
\begin{tabular}{@{}clllccc@{}}
\toprule
Fold & Amateurs & Experienced, hall & Experienced, room & Stroke & Group & Hall only \\
\midrule
1 & 5, 7, 8, 10, 22, 23, 28 & 33, 42 & 49, 53, 54 & 68.4 & 75.2 & 77.0 \\
2 & 2, 11, 16, 17, 27, 30 & 36, 37, 39, 46 & 52 & 79.3 & 78.3 & 78.5 \\
3 & 3, 6, 15, 19, 24, 25 & 34, 40, 45, 55 & 47 & 81.7 & 77.4 & 76.1 \\
4 & 13, 14, 18, 26, 29, 31 & 32, 41, 43, 44 & 48 & 83.8 & 89.3 & 87.7 \\
5 & 1, 4, 9, 12, 20, 21 & 35, 38 & 50, 51 & 83.7 & 78.5 & 79.5 \\
\bottomrule
\end{tabular}
\end{table*}

\begin{table*}[!t]
\centering
\caption{Accuracy (\%) of every network variant for each of the three seeds, mean over the five folds.}
\label{tab:seeds}
\footnotesize
\begin{tabular}{@{}l ccc ccc ccc@{}}
\toprule
 & \multicolumn{3}{c}{Stroke} & \multicolumn{3}{c}{Group} & \multicolumn{3}{c}{Group, hall only} \\
\cmidrule(lr){2-4}\cmidrule(lr){5-7}\cmidrule(l){8-10}
Model or input & 0 & 1 & 2 & 0 & 1 & 2 & 0 & 1 & 2 \\
\midrule
ST-GCN, fixed skeleton graph & 80.7 & 78.4 & 79.0 & 79.3 & 80.0 & 79.8 & 78.6 & 81.0 & 79.7 \\
Learned graph offset added & 83.8 & 83.6 & 83.6 & 83.7 & 81.7 & 83.8 & 79.4 & 81.2 & 80.8 \\
Identity adjacency & 73.4 & 77.3 & 75.9 & 76.6 & 76.8 & 76.6 & 77.8 & 81.2 & 78.7 \\
ST-GCN on bone vectors & 79.2 & 79.8 & 79.5 & 80.7 & 79.1 & 79.6 & 81.1 & 82.3 & 81.1 \\
Temporal CNN, no graph & 86.1 & 85.4 & 86.1 & 83.9 & 83.6 & 83.7 & 82.5 & 83.1 & 83.7 \\
BiLSTM, two layers & 83.8 & 82.9 & 82.9 & 84.1 & 84.6 & 84.5 & 82.7 & 83.1 & 83.4 \\
Temporal Transformer & 82.5 & 83.5 & 84.2 & 85.2 & 83.1 & 83.8 & 82.6 & 82.5 & 80.9 \\
MLP on the flattened clip & 83.4 & 82.6 & 82.4 & 84.5 & 83.2 & 82.8 & 83.0 & 83.2 & 82.6 \\
Positions only (no velocity) & 78.7 & 78.1 & 79.6 & 79.7 & 79.7 & 78.0 & 79.9 & 81.5 & 79.4 \\
No augmentation & 72.2 & 73.8 & 74.1 & 79.7 & 77.5 & 79.0 & 79.4 & 80.6 & 80.2 \\
Single frame & 55.7 & 54.4 & 57.1 & 75.5 & 75.2 & 75.5 & 76.3 & 76.1 & 75.5 \\
Shuffled frames, positions only & 69.6 & 70.1 & 70.2 & 75.4 & 76.2 & 75.2 & 78.1 & 76.8 & 77.4 \\
Permuted labels & 14.3 & 14.8 & 19.1 & 52.4 & 50.2 & 47.6 & 51.7 & 61.2 & 55.8 \\
\bottomrule
\end{tabular}
\end{table*}

\section{Reproducing the Results}
The steps run in this order: the pose estimates are extracted from the RGB videos; the networks are trained for every fold, task and seed; the linear probes and controls are fitted on the same folds; the files are hashed; the saved models are probed by occlusion; and one script writes every number, table and figure of this paper from the stored outputs.
The ancillary files contain these scripts and the per-run results, so that the tables can be rebuilt without retraining.
Training depends on the graphics hardware in its last digits; the logistic regressions are deterministic.

\IEEEtriggeratref{60}

\end{document}